\documentclass[twoside,11pt]{article}

\usepackage{jmlr2e}

\usepackage{blindtext}

\usepackage{url}
\usepackage{booktabs}       %
\usepackage{amsfonts}       %
\usepackage{nicefrac}       %
\usepackage{microtype}      %

\usepackage[svgnames]{xcolor}         %
\usepackage{enumitem}
\usepackage{thmtools}
\usepackage{thmtools}
\usepackage{thm-restate}
\usepackage{bbm}
\usepackage{algorithm}
\usepackage{mathtools}
\usepackage{algpseudocode}
\usepackage[most]{tcolorbox}
\usepackage{tabularx}
\usepackage{array}
\usepackage{wrapfig}
\usepackage{enumitem}

\usepackage{amsmath,amsfonts,bm}

\def\eqref#1{equation~\ref{#1}}

\def\1{\bm{1}}

\DeclareMathAlphabet{\mathsfit}{\encodingdefault}{\sfdefault}{m}{sl}
\SetMathAlphabet{\mathsfit}{bold}{\encodingdefault}{\sfdefault}{bx}{n}

\DeclareMathOperator*{\argmax}{arg\,max}
\DeclareMathOperator*{\argmin}{arg\,min}

\usepackage{cleveref}
\usepackage{multirow}
\usepackage{tabularx}
\usepackage{array}
\usepackage[figuresright]{rotating}
\newcolumntype{Y}{>{\centering\arraybackslash}X}

\newtcolorbox[auto counter, number within=section]{myalgobox}[2][]{%
  colback=gray!5!white, colframe=gray!15!white,
  boxrule=0.8mm, arc=4mm, width=\linewidth,
  fonttitle=\bfseries, coltitle=black,
  title={Box~\thetcbcounter:~#2}, %
  label=#1
}

\usepackage{lastpage}

\ShortHeadings{A Successor-Measure-Based Framework for Unsupervised RL}{Agarwal and Chuck and Sikchi and Hu and Rudolph and Niekum and Stone and Zhang}
\firstpageno{1}

\begin{document}

\title{A Successor-Measure-Based Framework for Unsupervised RL}

\author{\name Siddhant Agarwal$^{*, \dagger, 1}$
\email siddhant@cs.utexas.edu
\AND 
\name Caleb Chuck$^{\dagger, 1}$
\email calebc@cs.utexas.edu
\AND 
\name Harshit Sikchi$^{\dagger, 1}$
\email hsikchi@utexas.edu
\AND 
\name Jiaheng Hu$^{1}$
\email jiahengh@utexas.edu
\AND 
\name Max Rudolph$^{1}$
\email mrudolph@cs.utexas.edu
\AND 
\name Scott Niekum$^{\ddagger,2}$
\email sniekum@cs.umass.edu
\AND 
\name Peter Stone$^{\ddagger,1}$
\email pstone@cs.utexas.edu
\AND 
\name Amy Zhang$^{\ddagger,1}$
\email amy.zhang@austin.utexas.edu\\ \\
\addr \textit{$^*$ Corresponding Author} \\
    \textit{$^\dagger$ Equal Contribution} \\
    \textit{$^\ddagger$ Equal Advising} \\
    \textit{$^1$ The University of Texas at Austin}\\
    \textit{$^2$ University of Massachusetts, Amherst}
}

\editor{}

\maketitle

\begin{abstract}

In many sequential decision-making domains, the same underlying dynamics are used to solve a wide variety of tasks. Unsupervised reinforcement learning (URL) is a promising approach for developing such
generalist agents. Rather than assuming a given reward function, URL algorithms leverage a pretraining stage that consists of using reward-free interactions to learn an abstraction of the environment. We can then leverage that pretraining
to quickly obtain performant policies for complex downstream tasks. To this end, a wide
range of algorithmic paradigms have been proposed, such as Goal-Conditioned RL, Skill
Learning and Successor Features, that utilize pretraining to quickly solve some class of
downstream RL problems. Amid these disparate objectives lies the open problem of selecting the appropriate paradigm for any particular domain. We present a successor-measure-based framework as an ideal, intractable, two-phase framework to compare, analyze, and combine these diverse URL paradigms through a unifying thread. We demonstrate how this framework can be used to derive new algorithms by intelligently combining various paradigms on both discrete and continuous environments.

\end{abstract}

\begin{keywords}
Unsupervised Reinforcement Learning, Representation Learning, Successor Measure, Self-supervised RL, Deep Reinforcement Learning
\end{keywords}

\section{Introduction}

Reinforcement Learning (RL) algorithms learn policies by identifying the complex interplay between actions, dynamics, and reward through trial and error. While RL has seen tremendous success across different fields~\citep{chervonyi2025goldmedalistperformancesolvingolympiad, fusion, gt-sony, guo2025deepseek, alphazero, fawzi2022discovering}, most RL algorithms still rely on using a large number of environment interactions to learn a policy, which can be prohibitively expensive. In many settings, such as robotics, the agent needs to solve multiple tasks within a single environment, each described by a different reward function. Learning a new policy for each new task can be even more expensive. 
In response, Unsupervised RL (URL) offers a suite of techniques to pretrain a useful characterization of the reward-free environment, enabling the efficient learning of performant policies for a wide variety of tasks. 

Over the years, many URL algorithms~\citep{ma2022vip,touati2023does,agarwal2024proto,parkmetra,wang2024skild,hu2024disentangled,gregor2016variational,machado2017laplacian,laskin2021urlb} have been proposed for pretraining in the reward-free setting. Through these algorithms, structures as varied as state encoders~\citep{rudolphlearning}, latent skills~\citep{eysenbach2021information}, successor representations~\citep{dayan1993improving}, or goal-conditioned policies~\citep{agarwal2023f} can be pretrained, and then utilized for rapid downstream policy inference. 
Reward-free pretraining amortizes the cost of acquiring environmental knowledge across tasks, but URL methods differ in the computation required to convert that knowledge into a policy for a new reward.
Despite their shared purpose, these approaches optimize different objectives and learn seemingly disparate objects.
Differences in objectives, representations, and inference procedures obscure which downstream tasks each method can solve and at what computational cost. They also make it difficult to determine when components from different paradigms can be combined without losing the information required for downstream control.

We present a unifying framework that allows us to compare, contrast, and define new URL methods through a common lens. The framework consists of two phases, the \emph{Reward-Free} phase and the \emph{Reward-Based} phase. 
The \emph{Reward-Free} phase involves learning a representation (explicitly or implicitly)  of successor measures for a distribution of policies, while the \emph{Reward-Based} phase infers a policy for any given task from a task distribution. Successor measures describe the expected future visitation induced by a policy. They factor out the entire temporal component of predicting the outcomes of any task into task-independent, reusable representations, allowing fast policy evaluation. 
This makes successor measures a natural common formalism for analyzing what URL methods learn during reward-free pretraining and how they use it for downstream policy inference. 
A policy’s return for a downstream task is obtained by integrating the task’s reward against this measure, providing a reward-independent description of behavior that can be reused across tasks. 
While representing successor measures for all possible policies and inferring optimal policies for any task is intractable, the framework formalizes the approximations made by various algorithmic paradigms in defining the policy and task distributions. These approximate definitions highlight the expected performance of these paradigms and the computational efficiency during policy inference. For instance, in Goal-Conditioned RL, a pretrained goal-conditioned policy can enable direct policy inference, while a learned dynamics model can support optimization under a broader family of downstream rewards; however, obtaining a policy for a new reward may require additional planning or policy optimization. 
We characterize each paradigm by its assumed policy space and the task space, the predictive information it retains, and its downstream inference procedure. This characterization identifies the requirements for combining pretrained representations with different inference procedures and provides a systematic recipe for creating and analyzing these combinations.
\emph{Notably, we show that a combination can be effective when the policy space represented by one paradigm contains the desired policies for the task space of the other paradigm. A combination will perform poorly when downstream inference requires behaviors that the pretrained representation does not support.}

Recent work has attempted to establish bridges between different clusters of concepts, such as successor representations to state abstractions~\citep{agarwal2024proto, fb}, and goal-conditioned RL to variational skills and empowerment~\citep{variational_gcrl}. Unlike these papers, our objective is to systematically unify a wider set of URL algorithms to study the assumptions and approximations they make under a common formalism. This unification enables us to study paradigms such as Laplacian Representations and Mutual Information Skill Learning, whose relation to successor measures is less immediate. 
The framework also predicts when the derived combinations of different URL paradigms are likely to succeed or fail. 
While we do not entirely cover the myriad of Unsupervised RL techniques, we illustrate that a large number of existing approaches for URL can be shown to be instances of the unified framework. These include Goal-Conditioned RL (GCRL)~\citep{ma2022vip}, Mutual Information Skill Learning (MISL)~\citep{zheng2025can, eysenbach2021information}, Proto Successor Measures (PSM)~\citep{agarwal2024proto}, Laplacian Representations (Lap)~\citep{pvf_icml, pvn}, Successor Features (SF)~\citep{dayan1993improving, barreto2018successor},
Controllable Representations~\citep{islam2023agent, rudolphlearning} and World Models~\citep{Hafner2020Dream, ding2024diffusion}. 
These approaches are linked by the common property that they learn some quantity or structure of the environment during pretraining that enables reasoning about future occupancy distributions. The proposed framework makes three contributions: 
\begin{enumerate}
    \item Systematically unifies diverse URL algorithmic paradigms and provides a common framework to study the assumptions made by each. 

    \item Illustrates the performance vs. efficiency trade-offs of these paradigms as a direct consequence of the assumptions they make. 

    \item Provides a principled way to cross-combine these paradigms to derive and evaluate novel algorithms by making sure that the policy space and task spaces assumed by the different paradigms align. The best-performing (with high efficiency) combination (SF or PSM with World Models), established using discrete and continuous experiments, uses paradigms with large policy spaces and task spaces. In continuous domains, the best-performing combination (PSM + World Models) performs 125\% better than the worst-performing combination (GCRL + SF), as predicted by our framework.
\end{enumerate}

The remainder of this article is organized as follows. 
We first discuss some preliminaries and introduce the notations that will be used throughout the article. 
Subsequently, we present a unified framework of successor measures that encompasses the majority of algorithm classes used for URL. 
In Section \ref{sec:url_obj}, we formalize the framework and the mechanism of obtaining tractable algorithms by assuming compact policy and task spaces. 
Next, in Section \ref{sec:url}, we illustrate these assumptions made by each of the URL paradigms. 
We discuss some of the trade-offs of these paradigms as a direct consequence of the assumptions in Section \ref{sec:takeaway1}. Finally, in Section \ref{sec:takeaway}, we empirically establish the performance vs. efficiency trade-off, while providing evidence for some successful and unsuccessful combinations as predicted from our framework.  

\vspace{-8pt}
\section{Preliminaries}
\label{sec:url_problem}
\vspace{-5pt}

A Markov Decision Process is a stochastic process defined as $(\mathcal{S}, \mathcal{A}, P, r, \gamma)$ where $\mathcal{S}$ denotes the set of states; $\mathcal{A}$ denotes the set of actions; $P: \mathcal{S} \times \mathcal{A} \rightarrow \Delta(S)$ is the transition probability function, where $p(s' \mid s, a)$ is the probability of transitioning to state $s'$ from state $s$ after taking action $a$;  $r: \mathcal{S} \rightarrow \mathbb{R}$ is the reward function; and $\gamma$ is the discount factor. A policy, $\pi: \mathcal{S} \rightarrow \Delta(\mathcal{A})$, is a function that outputs a distribution of actions for every state. The agent observes states and actions, but does not know the MDP's transition or reward functions, $P$ or $r$. The RL Problem is to enable the agent to find the optimal policy $\pi^*$ that maximizes $J(\pi) = \mathbb{E}_\pi[\sum_t \gamma^t r(s_t)]$. Reward-free MDPs~\citep{apprenticeship_andrewng, touati2023does, agarwal2024proto} are defined as $(\mathcal{S}, \mathcal{A}, P, \gamma)$. Any dynamical system can be approximated using a reward-free MDP, and infinitely many reward functions can be designed for an (MDP\textbackslash R).

\textbf{Successor Measure: } 
Successor representations, introduced in \cite{dayan1993improving}, characterize the expected discounted occupancy of states under a given policy. We use the following state-action formulation, $SR^\pi(s, a, s^+) = \mathbb{E}_\pi[\sum_{t\ge 0} \gamma^t \mathbbm{1}_{s_{t+1}=s^+}|s, a]$. Successor measures are a generalization of successor representations to continuous spaces~\citep{fb_prec}.

Mathematically, a successor measure defines the measure over future states visited as $M^\pi$, $M^\pi(s,a,X)=  \mathbb{E}_\pi[\sum_{t\ge 0} \gamma^t \mathbbm{1}_{s_{t} \in X} | s_0 = s, a_0 = a ] ~~,  X\subset \mathcal{S}$. Intuitively, it is the expected discounted number of visits to $s^+ \in X$, starting from state $s$, taking action $a$,  and following the policy $\pi$ thereafter. The most common form of successor measure is $M^\pi(s, a, s^+)$ i.e the discounted measure of ending in the state $s^+$.  

\textbf{Unsupervised RL: } While widely discussed, Unsupervised RL has not been concretely defined, and diverse methods have self-described as URL algorithms. 
These algorithms can be grouped under different paradigms according to the problem they are trying to solve. These paradigms include Goal-Conditioned RL, Skill Learning, Successor Features, and more. In this paper, we consider paradigms that fit within the proposed successor measure framework.  

Specifically, this article considers several URL algorithms defined by two phases: a \emph{Reward-Free} phase and a \emph{Reward-Based} phase. In the \emph{Reward-Free} phase, the agent acts in a reward-free MDP (represented as MDP\textbackslash R) to learn a representation $\mathcal{F}$ for the MDP -- this could be value functions, state representations, policies, etc. The agent then uses the representation $\mathcal{F}$ for efficient policy learning when the task is provided during the \emph{Reward-Based} phase. This two-phase formulation is closely related to reward-free exploration, where an agent first collects trajectories without a prespecified reward function and subsequently computes policies for given reward functions \citep{jinrewardfree}. URL algorithms are often applied to situations where several \emph{Reward-Based} phases are expected to follow a common \emph{Reward-Free} phase, i.e., the agent is expected to solve several tasks, making the efficiency of the \emph{Reward-Based} phase a useful metric for studying these algorithms. 

\textbf{Notation: } We retain notation commonly used in the corresponding literature and define method-specific quantities locally. In particular, $\phi$ denotes a method-specific representation or function, such as a state encoder, basis function, or potential function; its role, domain, and codomain are specified when the corresponding method is introduced. We use $z \in \mathcal{Z}$ to index a family of policies, writing $\pi_z(\cdot \mid s) = \pi(\cdot \mid s,z)$. A distribution over $z$ induces a distribution over the corresponding policies.
For instance, in goal-conditioned RL, $z$ specifies a goal, whereas in skill learning, it specifies a skill. 

In some paradigms, we will use vector notation for functional forms. In general, for any function $f:A \rightarrow B$, $\mathbf{f}$ is a matrix with $|A|$ rows and dimensionality of $B$ as the number of columns. For instance, since the reward function is defined as $r: \mathcal{S} \rightarrow \mathbb{R}$, $\mathbf{r}$ will be a $ | \mathcal{S} | $- dimensional vector or a $ | \mathcal{S} | \times 1$ matrix. This vectorized form would be particularly useful when discussing paradigms like Successor Features. A state representation, $\phi(s)$ would be a $d \times 1$ matrix ($d$ being the dimension) while $\bm{\phi}$ would be a $|\mathcal{S}| \times d$ matrix. 

\section{Related Work}

Each of the discussed unsupervised RL paradigms is a well-researched field on its own. It's only natural for prior work to study connections between diverse paradigms. For instance, contrastive objectives like InfoNCE~\citep{oord2018representation}, which have been commonly used for representation learning, have been shown to have relations with Goal-Conditioned RL~\citep{eysenbach2022contrastive} and Mutual Information Skill Learning~\citep{zheng2025can}. While this connection has already been established between GCRL and MISL, further connections were established through the lens of variational empowerment~\citep{variational_gcrl}. Similarly, \cite{pvn} has also explored some relation between Laplacian decomposition of value functions with GCRL and successor measures. \cite{machado_eigenoptions, Stachenfeld_eigen} have further explored the connections between Laplacian Eigenvectors and successor measures. Proto Successor Measure~\citep{agarwal2024proto} has shown a possible reduction of its method to successor features. It also establishes connections to Laplacian Representations. The connections and relations established in these papers motivate a larger unification of the various URL paradigms under a common framework. While these papers study and analyze these connections, they are limited to examining connections between two or three paradigms. We, on the other hand, systematically unify the commonly used paradigms into a common structure that can be used to thoroughly study them and design novel algorithms.

 Related surveys provide background on state representation learning (Echchahed and Castro, 2025), pretraining in deep RL (Xie et al., 2022), and goal-conditioned RL (Liu et al., 2022).
We provide a framework that unifies a range of URL paradigms and studies them jointly, under a common notation, by characterizing their policy and task assumptions and their representation spaces. 
 These not only have limited scope, but also provide only a taxonomy of prior work within their scope. Our goal is to use the framework for algorithm design and to study the trade-offs between different paradigms. We have discussed the related work for each paradigm in detail in Appendix \ref{sec:extended_related_work}. 

\vspace{-3pt}
\section{The Successor Measure as a Unifying Objective}
\label{sec:url_obj}
\vspace{-3pt}

In this section, we present the successor-measure-based framework which will be used to unify diverse URL paradigms. This framework consists of a simple objective of learning a representation of the successor measure for all policies during the \emph{Reward-Free} phase. This representation is then used for efficient policy inference for any downstream reward during the \emph{Reward-Based} phase.  
Because the complete realization of this framework is intractable, we introduce a mechanism to derive tractable solutions by assuming reduced policy spaces and task spaces. In Section \ref{sec:url}, we discuss how a number of existing URL paradigms stem from this framework by their choices of assumptions.

\vspace{-3pt}
\subsection{The Unified Framework}
\vspace{-3pt}
\label{sec:unified}
Policy optimization for any reward function can be rewritten using successor measures~\citep{kemeny1969finite,fb, agarwal2024proto}: 
\begin{equation}
    \pi^* = \argmax_\pi \sum_{s^+} M^\pi(s, a, s^+) r(s^+).
    \label{eq:inf1}
\end{equation}
Equation \ref{eq:inf1} indicates why successor measures form such a crucial element in URL algorithms -- it provides reward-independent representations and a linear objective for policy optimization. In other words, these representations do not assume or depend on a pre-defined task distribution, and the policy optimization is efficient as policy evaluation for any policy is made linear. 

The core question during the \textit{Reward-Free} phase is: \emph{how can we frontload computation for policy optimization to a pretraining stage when we don't have access to reward functions?} Successor measures provide the answer to this question due to two key traits: 1) they are reward-free representations that can convert policy optimization into a linear objective, and 2) they characterize the notion of predicting the future distribution of an agent for any policy, which can be seen as the controllability of the agent. 
During the policy inference stage, these pretrained representations mapping from policies to a corresponding induced successor measure can be utilized to provide an effective
policy efficiently for any given reward function. In practice, based on assumptions about the distribution over downstream tasks/rewards and varying assumptions about the policy inference stage, prior URL algorithms suggest seemingly different pretraining objectives. Our proposed unified objective for unsupervised RL that covers a broad class of prior methods can be denoted as follows.

\begin{myalgobox}[algobox]{Unified Objective}
\textbf{Reward-Free Phase}

\begin{equation}
\begin{aligned}
    \textit{Learn: } & M^\pi(s, a, s^+) \quad \quad
    \forall s \in \mathcal{S} \quad \quad
    \forall a \in \mathcal{A} \quad \quad
    \forall s^+ \in \mathcal{S} \quad \quad
    \forall \pi \in \Pi
\end{aligned}
\end{equation}

\textbf{Reward-Based Phase :}
\begin{equation}
    \textit{For a reward } ~r, \textit{obtain} ~~\pi^* = \argmax_{\pi \in \Pi} \sum_{s^+}M^\pi(s, a, s^+)r(s^+)
    \label{eq:inf}
\end{equation}
\vspace{-8pt}
\end{myalgobox}

\begin{restatable}{proposition}{rlu}
    The framework presented in the Algorithm Box \ref{algobox} is sufficient to produce optimal policies for any reward function. 
\end{restatable}

The successor-measure-based unified framework is simple: Learn successor measures for all policies ($\Pi$ represents the class of all possible policies in the MDP), for all state-action pairs. Then policy inference is simply a search using the linear product of successor measure and reward, as seen in Equation~\ref{eq:inf}. However, this simple framework in its full form is still intractable.

The main reason for intractability is that there is no way to characterize the class of all possible policies: $\Pi$. There are $|\mathcal{A}|^{|\mathcal{S}|}$ possible deterministic policies in an MDP with finite state and action spaces, and this number is infinite for MDPs with continuous states or actions. How can we perform an efficient search for $\pi \in \Pi$ during the policy inference phase from such a large non-parametric set? We introduce a mechanism to derive tractable approximations in the next section, which we will show has connections to the different prior URL algorithms.

\vspace{-3pt}
\subsection{Tractable Approximations using Reduced Policy and Task Spaces}
\vspace{-3pt}

 To tackle the intractability, different URL algorithm paradigms define a parametric approximation of the policy class using a latent representation $z$. Mathematically, $\Pi_z \coloneqq \{ \pi_z| z\in \mathcal{Z}\}$ with $\pi_z \in \Pi_z$ being reduced to $z \in \mathcal{Z}$. As a consequence, these frameworks have to additionally define $\mathcal{T}$, which is the set of reward functions for which their policy inference can be performed. Most of the paradigms try to ensure that $\Pi_z$ covers most of the desirable policies for the assumed task space $\mathcal{T}$.

 Different URL paradigms make different choices for $\Pi_z$ and $\mathcal{T}$. Some examples of choices for the latent parametric set $\mathcal{Z}$ could be: a set of goals \citep{kaelbling1993learning}, a set of skills \citep{daiyn}, a set of possible linear weights for the reward span~\citep{fb}, or a discrete codebook~\citep{agarwal2024proto}. These choices define the performance vs. efficiency trade-off of these paradigms. A large $\Pi_z$ implies a more complex and involved \emph{Reward-Free} phase as well as a more computationally heavy \emph{Reward-Based} phase, as the search for the optimal policy is over a larger set. But, a larger $\Pi_z$, in general, allows a larger $\mathcal{T}$ as there a way larger set of tasks that can be covered so the performance of the method improves. Goal-Conditioned RL, on one hand, has a small $\Pi_z$ and $\mathcal{T}$, but its policy inference is simply indexing the goal-conditioned policy with the goal. World Models, on the other hand, have a large $\Pi_z$ and $\mathcal{T}$ but are computationally heavy during inference. Choosing paradigms to combine to derive novel algorithms also requires a closer look at $\Pi_z$ and $\mathcal{T}$. A combination where the good policies of the tasks expected in $\mathcal{T}$ of a paradigm are covered by $\Pi_z$ of the other paradigm performs well. However, if $\Pi_z$ does not cover the desired policies, the combination is not expected to perform well. As an example, SF and PSM have a large $\Pi_z$, so combining them with paradigms like World Models improves performance. Conversely, combining Goal-Conditioned RL or MISL with SF leads to poor performance due to policy coverage mismatch. While alignment between policy and task spaces is important for a performant combination, performance also depends on the inductive biases of the successor-measure representation and whether the learned estimates are sufficiently accurate for the chosen inference procedure. As discussed in Section \ref{sec:url}, different paradigms retain different information about the successor measure, which guides the design of their inference procedures.
 Section \ref{sec:takeaway} discusses such observations in detail. In the next section, we will describe assumptions made for both sets by each URL paradigm.

\vspace{-5pt}
\section{Unsupervised RL Objectives under the Lens of Unification}
\label{sec:url}
\vspace{-5pt}
The diverse URL paradigms build practical algorithms by choosing tractable definitions of the policy space $\Pi_z$ and the task space $\mathcal{T}$. Additionally, they approximate $M^\pi$ using an inductive structure and set the learning objectives for the \textit{Reward-Free} and \textit{Reward-Based} phases accordingly. In this section, we formalize the assumptions and the objectives used by the URL paradigms. 
Table \ref{tab:design_decisions} illustrates how the different paradigms emerge as a result of these approximations. Table \ref{tab:unify} later provides a summary of the equivalences and unification discussed in this Section. 
A detailed study about the trade-offs and algorithm design is provided in the subsequent sections. 
All proofs for the theorems are included in the Appendix.

\begin{table}[t]
\centering
\small
\begin{tabularx}{\textwidth}{|p{2cm}|Y|Y|Y|Y|}
\hline
\textbf{Algorithm Class} & \textbf{$\Pi$} & \textbf{$\mathcal{T}$} & \textbf{Reward-Free objective} & \textbf{Reward-Based objective} \\
\hline

GCRL & 
\small{Goal-reaching} & 
\small{Goal-reaching} & 
\small{TD/Contrastive} & \small{Direct Query} \\
\hline

MISL & 
\small{At most $|S|$ skills} & 
\small{Set of rewards for which the skills are optimal
} & 
\small{Two-player} & \small{Search} \\
\hline

SF & 
\small{Policies optimal for $\mathcal{T}$
} & 
\small{$r(s) = \phi(s)^T z, \quad z \in \mathbb{R}^d$} & 
\small{TD} & \small{Linear Regression
} \\
\hline

PSM & 
\small{Discrete codebook
} & 
\small{No restriction} & 
\small{TD} & \small{Constrained LP
} \\
\hline

Lap & 
\small{Uniformly random
} & 
\small{Rewards such that the optimal values are within the convex hull of state-reaching values}  & 
\small{Eigen-decomposition} & 
\small{LSPI}\\
\hline

CR & 
\small{Dataset policy
} & 
\small{No restriction}  & 
\small{Self-supervised} & \small{Encoder RL} \\
\hline

World Model & \small{Policy covered by the dataset
} & \small{Reward covered by the dataset
} & \small{Supervised} & \small{Planning}  \\
\hline
\end{tabularx}
\vspace{0.1cm}
\caption{Unsupervised RL paradigms as tractable approximations of the successor-measure-based unified objective with choices for Reward-Free and Reward-Based optimization objectives}
\label{tab:design_decisions}
\vspace{-0.5cm}
\end{table}

\subsection{Goal-Conditioned Reinforcement Learning (GCRL)}
\label{sec:gcrl}

Goal-Conditioned RL (GCRL) refers to a class of algorithms that learn policies to reach goal states $g \in \mathcal{G}$, where the set of goals, $\mathcal{G} \subseteq \mathcal{S}$, is a subset of the state space. While GCRL algorithms do train for a set of reward functions, they have also been studied through the lens of URL. Since $\mathcal{G} \subseteq \mathcal{S}$, GCRL algorithms can be considered learning in a reward-free MDP with a strong assumption about the set of downstream tasks.

\subsubsection{Mathematical Setup}

GCRL algorithms operate on Goal-Conditioned MDPs~\citep{kaelbling1993learning} which are denoted by, $(\mathcal{S}, \mathcal{A}, P, \mathcal{G}, \gamma)$. The \textit{Reward-Free} phase involves the agent learning a goal-reaching value function ($V(s, g)$) or goal-reaching policies $\pi(a|s;g)$, which optimizes for a goal-conditioned reward function. The \textit{Reward-Based} phase is a simple query of these value functions and the policies for the required goal. The most commonly used goal-conditioned reward function is simply $\mathbbm 1(s=g)$. However, a wide variety of alternative reward functions can be derived based on this reward class, including: $-\mathbbm{1}(s\neq g)$ and probabilistic $p(s = g)$.

The distribution of policies represented by these methods is optimal goal-reaching policies. So, representing these policies using $z$ implies that $z$ simply corresponds to the goal the policy is optimal for. In other words, $\pi_z$ is the optimal policy for goal $z$. Hence the space of all $z$s, $\mathcal{Z}$ is simply $\mathcal{G}$.

\subsubsection{Unifying GCRL}

The equivalences between GCRL and successor measures have already been hinted at in contrastive RL~\citep{eysenbach2022contrastive}, where GCRL was seen as a density estimation problem. We formally extend this hinted equivalence by defining the following assumptions for the successor-measure-based unified framework.  

\begin{assumption}
    [GCRL Policy Assumption] $\Pi_z = \{ \pi_z| z \in \mathcal{G}; \pi_z \text{is optimal to reach }z\}$.
    \label{asm:gcrl1}
\end{assumption}

 This assumption formally defines the tractable class of policies that is considered by GCRL. Consider the next assumption on the set of tasks or rewards ($\mathcal{T}$) for which GCRL performs policy inference, 

\begin{assumption}
    [GCRL Reward Assumption] $\mathcal{T} = \{r_z(s)| r_z(s) = p(s=z) \quad$$ \quad \forall z \ \in \mathcal G$ \}.
    \label{asm:gcrl2}
\end{assumption}

 With the assumptions formally defined for GCRL, we can bring GCRL into the unified objective:

\begin{restatable}{theorem}{rlugcrl}
    With $\Pi_z$ and $\mathcal{T}$ defined as per Assumptions~\ref{asm:gcrl1} and~\ref{asm:gcrl2}, GCRL learns $Q^{\pi_z}(s,a) \propto M^{\pi_{z}}(s, a, z)$ for $s \in \mathcal{S},  z \in \mathcal{Z}, a \in \mathcal{A}$. The optimal policy inference for reward, $r_{z}$ is $\pi_z$ by construction.
    \label{th:rlugcrl}
\end{restatable}

Theorem \ref{th:rlugcrl} unifies GCRL with the successor measure framework. GCRL algorithms learn a representation for the successor measure only for optimal goal-reaching policies (queried at $s^+ = z$, not for arbitrary $s^+$).

\subsection{Mutual Information Skill Learning (MISL)}
\label{sec:misl} 

Skill Learning is a common URL paradigm for learning diverse skill policies. Often, these methods represent the skills using a latent variable $z \in \mathcal{Z}$ (where $\mathcal{Z}$ is the skill space) and corresponding skill-conditioned policies as $\pi(a|s,z)$ or $\pi_z$~\citep{zheng2025can,gregor2016variational,park2023controllability,campos2020explore,laskin2022cic,wang2024skild,hu2024disentangled, baumli2021relative}. Skill learning algorithms can be further classified into different categories based on the objective used to characterize the \textit{diversity} of the skill policies. In this article, we focus on Mutual Information Skill Learning (MISL) methods. 

\subsubsection{Mathematical Setup}

As mentioned, skill learning methods represent the skill latent variable using $z$. The distribution of policies represented by them is also given by the distribution of skill-conditioned policies learned by them. We will be using $z$ as the latent skill variable and $\mathcal{Z}$ as the skill space describing the distribution of policies, in this case, skills. 

Mutual-Information-Based Skill Discovery or Mutual-Information-Based Skill Learning or simply Mutual Information Skill Learning (MISL) refers to methods that characterize the \textit{diversity} of skills using mutual information. Explicitly, they learn skills by maximizing the mutual information $I(S; Z)$, where $Z$ is the random variable representing skill and $S$ is a random variable derived from the state visitation, such as the final state ($s_T$)~\citep{gregor2016variational}, any state along a skill-conditioned trajectory ($s_t$)~\citep{eysenbach2018diversity}, or the transition $(s_t, s_{t+1})$~\citep{baumli2021relative} encountered in the skill-conditioned trajectory.
Optimizing this mutual information objective directly is intractable. Instead, it can be decomposed in either the forward or reverse form, yielding different ways to approximate $I(S; Z)$ using entropy, $H$.

\begin{align}
I(S; Z) &= H(Z) - H(Z \mid S) \quad \text{(reverse)} \\
       &= H(S) - H(S \mid Z) \quad \text{(forward)}
\end{align}

The forward form leads to an objective of optimizing the skill-conditioned future-state occupancy ($p(s|z)$, where $s$ and $z$ are specific samples from the random variables $S$ and $Z$, respectively) while maximizing the overall state coverage ($H(S)$). 

\begin{equation}
I(S; Z) = \mathbb{E}_{s,z \sim p(s,z)} \left[ \log p(s \mid z) \right] - \mathbb{E}_{s \sim p(s)} \left[ \log p(s) \right]
\end{equation}

The reverse view often requires variational inference (using a variational distribution $q_\theta(z \mid s)$) to estimate the distribution of skills given a state (or transition) encountered during the execution of the skill. Specifically,

\begin{align}
I(S; Z) &= \mathbb{E}_{s,z \sim p(s,z)} \left[ \log p(z \mid s) \right] - \mathbb{E}_{z \sim p(z)} \left[ \log p(z) \right]  \\
&\geq \mathbb{E}_{s,z \sim p(s,z)} \left[ \log q_\theta(z \mid s) \right] - \mathbb{E}_{z \sim p(z)} \left[ \log p(z) \right] 
\end{align}

\subsubsection{Unifying MISL}

We demonstrate that the variational distribution $q(z|s)$ can be used to estimate successor measures (Theorem \ref{th:misl1}). The policy class $\Pi_z$ is not generally fixed in MISL, but rather emerges as a property of the objective. At convergence, the following assumption holds, 

\begin{assumption}
    [MISL Policy Assumption] Let $\mathcal{Z}$ be the set of diverse skills recovered by MISL, $\Pi_z = \{ \pi_z| z \in \mathcal{Z}$ i.e. $\pi_z$ is a  skill discovered by MISL $\}$.
    \label{asm:misl1}
\end{assumption}

The set of skills discovered by MISL algorithms can be discrete~\citep{daiyn, eysenbach2021information} or continuous~\citep{parkmetra, zheng2025can}. \citet{eysenbach2021information} finds that $\mathcal{Z}$ represents the set of policies optimal for some reward function and, in general, MISL does not recover all optimal policies.

We can define the assumption on the set of tasks considered by MISL,

\begin{assumption}
    [MISL Reward Assumption] $\mathcal{T} = \{ r(s) ~|~ \exists ~z \in \mathcal{Z} \text{ s.t. }$ \\
    $ \pi_z \in \argmax_\pi \mathbb{E}_\pi [\sum_t \gamma^t r(s_t)] \}$.
    \label{asm:misl2}
\end{assumption}

Finally, we can connect MISL to the unified objective using Theorem \ref{th:misl1}:

\begin{restatable}{theorem}{rlumisl}
    For $\Pi_z$ defined using Assumption \ref{asm:misl1} and $\mathcal{T}$ defined using Assumption $\ref{asm:misl2}$, MISL objectives approximate $M^{\pi_z}(s, s^+)$ as $\frac{q(z|s^+, s)p(s^+|s)}{(1 - \gamma)p(z)}$ for $s \in \mathcal{S}$, and $s^+ \in \mathcal{S}$. The policy inference can be performed by searching through the space of $z \in \mathcal{Z}$ for rewards defined in $\mathcal{T}$.
    \label{th:misl1}
\end{restatable}

Theorem \ref{th:misl1} illustrates the decomposition of the successor measure, as approximated by MISL. $q(z|s^+, s)$ is simply the variational distribution learned in the reverse view, and $p(s^+|s)$ implies reachability. The $(1 - \gamma)$ is needed as $M^\pi$ is defined as an unnormalized successor measure. 

The policy inference step in the above theorem is not as simple as described, as the set of rewards $\mathcal{T}$ is not known. Prior work has used hierarchical policy inference~\citep{daiyn} and warm-starting their policy networks~\citep{daiyn} or exploration buffers~\citep{eysenbach2021information, zahavy2022discovering}.

\subsection{Successor Features (SF)}

A commonly studied class of multi-task RL and unsupervised RL algorithms is Successor Features \citep{barreto2018successor}, which extend the Successor Representations introduced in \cite{dayan1993improving}. These approaches assume that the set of reward functions can be spanned by state functions, $ r(s) = \phi(s)^\top w$ for some weight $w$, and learn optimal policies for these reward functions. A recently explored line of research called zero-shot RL~\citep{touati2023does, fb}, is built out of Successor Features. 

\subsubsection{Mathematical Setup}

These algorithms learn policies for the set of reward functions that are spanned using state features, i.e., $r(s) = \sum_i^d \phi_i(s) w_i$ or commonly written in vectorized notation as, $\mathbf{r} = \bm{\phi} w$, where $\bm{\phi}$ are the state features, $\phi: \mathcal{S} \rightarrow \mathbb{R}^d$, and $w$ is the task-dependent linear weight vector, $w \in \mathbb{R}^d$. Having linearized the reward function, the Q functions can be decomposed as 
\begin{align}
    Q^\pi(s, a) &= \mathbb E_{\pi} \left[\sum_t \gamma^t r(s_t)|s_0=s, a_0=a\right] \nonumber \\
    &= \mathbb E_{\pi} \left[\sum_t \gamma^t \phi(s_t)|s_0=s, a_0=a \right]^\top w 
    = \psi^\pi(s,a)^\top w,
\end{align}

\noindent where $\psi^\pi(s, a)$ is called the successor feature, $\psi^\pi: \mathcal{S} \times \mathcal{A} \rightarrow \mathbb{R}^d$, and is defined as, $\psi^\pi(s, a) = \mathbb E_{\pi} \left[\sum_t \gamma^t \phi(s_t)|s_0=s, a_0=a\right]$. These successor features are a generalization over successor representation \citep{dayan1993improving} with state features, $\phi(s)$, replacing $\mathbbm{1}_{s}$. Learning the optimal policy $\pi_w$ for the reward, $\mathbf{r} = \bm{\phi} w$, leads to a fixed point iteration, $\pi_w = \argmax \psi^{\pi_w}(s, a)^\top w$. During the \textit{Reward-Based} phase, for any reward function, all that is needed is to find the correct $w$ for the reward, which can be obtained simply using linear regression, $w^* = \argmin_w (\bm{\phi} w - \mathbf{r})^2$. These methods do not need any rewards during training as they train for all rewards in the span of state features and can produce optimal (or near optimal) policies for any reward function (in the span) quickly, making SFs a popular choice for unsupervised RL and the recently introduced zero-shot RL~\citep{touati2023does}. 

\subsubsection{Unifying SF}
    
    The connections between successor features and successor measures have already been established in prior literature~\citep{touati2023does, agarwal2024proto}. Here, we situate prior work in the unified framework by first posing the assumption that follows from the definition of SF:

       \begin{assumption}
         [SF Reward Approximation] $\mathcal{T} = \{ r(s) | r(s) = \phi(s)^\top z$ for some $z \in \mathbb{R}^d\}$
        \label{asm:sf2}
    \end{assumption}

    To enable fast policy inference, prior work assumes an injective mapping between the optimal policy and reward. Optimal policies are represented by the same latent that defines the reward function linearly.
    
    \begin{assumption}
        [SF Policy Approximation]  $\Pi_z = \{ \pi_z ~| ~\pi_z $ is optimal for the reward $ r(s) = \phi(s)^\top z\}$.
        \label{asm:sf1}
    \end{assumption}
    This assumption has led to widespread success, as policy inference reduces to linear regression to find the $z$ that minimizes the squared distance to the reward function: $z^* = \argmin_z  [(\mathbf{r} - \bm{\phi} z)^2]$. This assumption also leads to suboptimalities as discussed in~\citep{sikchi2025fast}.

    With these assumptions, we can finally write the SF in terms of the unified objective, 
    \begin{restatable}{theorem}{rlusf}
        With $\Pi_z$ and $\mathcal{T}$ as defined by Assumptions \ref{asm:sf1} and \ref{asm:sf2}, SF methods learn $M^{\pi_z}(s, a, s^+) = \psi(s, a, z) (\bm{\phi}^\top \bm{\phi})^{-1}\phi^\top(s^+), \forall~s, s^+ \in \mathcal{S}$ and $a \in \mathcal{A}$. The inference on any reward function in $\mathcal{T}$ requires solving a linear regression problem,  $z^* = \argmin_z (\mathbf{r} - \bm{\phi} z)^2$.
        \label{th:sf1}
    \end{restatable}

The policy inference for SF involves solving a linear regression, which also has a closed-form solution. The Forward Backward representation~\citep{fb} modifies SFs to further make the inference more efficient. Several methods~\citep{park2024foundationpolicieshilbertrepresentations, zheng2025can, jajoo2026regularized} employ diverse state-abstraction objectives in conjunction with SF.

\subsection{Proto Successor Measures (PSM)}

A recently proposed method, Proto Successor Measures (PSM)~\citep{agarwal2024proto}, leverages the observation that successor measures satisfy linear Bellman equations. As a result, they can be represented using an affine set.

\subsubsection{Mathematical Setup}
PSM uses the linearity of the Bellman equations to define a decomposition of successor measures using basis vectors, $M^\pi(s, a, s^+) = \phi(s, a, s^+)^\top w^\pi + b(s, a, s^+)$, where $\phi: \mathcal{S} \times \mathcal{A} \times \mathcal{S} \rightarrow \mathbb{R}^d$ represents the basis, $b: \mathcal{S} \times \mathcal{A} \times \mathcal{S} \rightarrow \mathbb{R}$ represents the bias, and $w^\pi \in \mathbb{R}^d$ is a policy-dependent weight. This parameterization makes PSM similar to successor features, but the representation is simpler as $\phi$ is independent of policy $\pi$.

\subsubsection{Unifying PSM}
PSM directly learns a representation for $M^\pi$ and uses these representations to infer a policy for any reward function. PSM uses a discrete codebook $z \in \mathbb I^+$ to parameterize the distribution of policies. The policy $\pi_z$ is given by $\text{Uniform}(z + \text{hash}(s))$ where $\text{hash}(\cdot)$ represents a hash function. Formally, the approximation is as follows, 
\begin{assumption}
    [PSM Policy Assumption] $\Pi_z = \{ \pi_z ~|~ \pi_z = Uniform(z + hash(s))$, $z \in [0, 2^h] \cap \mathbb I \}$ where $h$ is the codebook dimension.
    \label{app:psm1}
\end{assumption}

PSM does not make any assumptions on the reward class and hence can produce optimal policies for $\mathcal{T} = 
\{$ All reward functions $\}$. The inference step requires solving a constrained linear program $\argmax_w (\bm{\phi}^T w) r$  s.t. $\bm{\phi}^T w + \bm{b} \geq 0$.

\begin{restatable}{theorem}{rlupsm}
    PSM learns $M^{\pi_z}(s, a, s^+) = \sum_i\phi_i(s, a, s^+) w^{\pi_z}_i + b(s, a, s^+)$ for $\pi_z \in \Pi_z$ as defined in Assumption \ref{app:psm1}. The optimal policy inference for PSM requires solving the constrained linear program $\argmax_w \bm{\phi} w r$  s.t. $\bm{\phi} w + b \geq 0$.
\end{restatable}

\subsection{Laplacian Representations (Lap)} 

Laplacian Representations are the approximate spectral decomposition of the graph Laplacian of the MDP. The eigenvectors of the Laplacian (either extracted approximately \citep{wulaplacian} or through matrix decompositions \citep{pvf_icml}) form the representation space and can be used to span quantities such as value functions and reward functions. 

\subsubsection{Mathematical Setup}

The combinatorial graph Laplacian matrix $\mathcal{L}$ is defined as $\mathcal{L} = D - A$ where $D$ is the degree matrix and $A$ is the adjacency matrix. The normalized Laplacian will be $I - D^{-1/2}AD^{-1/2}$. Computing the normalized Laplacian can be difficult; hence, methods \citep{mahadevan2007proto} have used the eigenvectors of the random walk operator for a random policy, $D^{-1}A$. 

The eigenvectors can be used to represent a variety of quantities such as value functions~\citep{pvf_icml, pvn}, reward functions~\citep{chandrasekar2025towards} and options~\citep{machado_eigenoptions}. In this section, we consider value function representations. Representing reward functions is similar to the discussion of Successor Features. The value functions are represented as, $V^\pi(s) = \sum_i \phi_i(s) w_i^\pi$ (or simply $\mathbf{V^\pi} = \bm{\phi }w^\pi$) where $\phi:\mathcal{S}\rightarrow \mathbb{R}^d$ are the eigenvectors, while $w^\pi$ is a policy-dependent d-dimensional linear weight vector. While \cite{mahadevan2007proto} approximated the graph Laplacian using a random walk operator, others \citep{pvn, bellemare2019geometricperspectiveoptimalrepresentations} simply minimize the regression loss against value functions of some auxiliary tasks.

\subsubsection{Unifying Laplacian Representations}

Prior work \citep{pvn, Stachenfeld_eigen} has drawn connections between these representations and successor representations/measures. 

\begin{assumption}
    [Lap Policy Assumption] $\Pi_z =\{ \pi_z | \mathbf{V^{\pi_{z}} = \phi^\top w} ~\text{for} ~ w \in \mathbb{R}^d, \mathbf{r_z}=\mathbbm{1}_{s=z}\}$.
\end{assumption}

The sets of downstream tasks and inference techniques are defined according to how these representations are used. 

\begin{restatable}{theorem}{rlupvf}
    The eigenvectors of the Laplacian are the same as those of $M^{\pi_U}(s, s^+)$. Therefore, Laplacian representations learn $M^{\pi_U}(s, s^+) = \bm{\phi} w$ for some linear weight $w$. 
\end{restatable}

This theorem builds on the discussions in \cite{pvn} and \cite{Stachenfeld_eigen}. This representation looks similar to PSM, but here the features span the successor measure for only the uniformly random policy.

The set of downstream tasks that can be solved by these methods is not trivial to define. \cite{bellemare2019geometricperspectiveoptimalrepresentations} describes how these spectral methods represent value functions belonging to the set $\mathcal{V} = \{ V | V$ is in the convex hull of $V^{aux} \}$ where $V^{aux}$ is the set of auxiliary value functions defined by the set $V^{aux} = \{ (I - \gamma P^\pi)^{-1} r_z \}$ and $r_z$ is an indicator reward $r_z = \mathbbm 1_{s=z}$. Formally, the assumption is as follows, 

\begin{assumption}
    [Lap Reward Assumption] $\mathcal{T} = \{ r~|~V^*_r \in \text{ConvexHull}(V^{aux}) \}$ where $V^{aux} = \{ (\mathbb I - \gamma P^\pi)^{-1} r_z \}$.
    
\end{assumption}

The inference method for these involves fitting $w^\pi$ according to the reward function and policy with methods such as LSPI.

\vspace{-10pt}
\subsection{Controllable Representations}
\vspace{-5pt}

Controllable Representation learning compresses the state to retain only the controllable factors, i.e. the components in the state that can be controlled. Several prior approaches~\citep{islam2023agent, lamb2022acstate, levine2024multistepinverseneed, rudolphlearning} have used inverse dynamics models, $p(a|s, s')$ to model controllability. These representations learn the minimum necessary state information to recover actions, but are often insufficient to measure long-term controllability. Extending these representations to multi-step requires k-step inverse dynamics models~\citep{islam2023agent, lamb2022acstate, levine2024multistepinverseneed} or recursive computations through Wasserstein distance~\citep{rudolphlearning}. 

\subsubsection{Mathematical Setup}

Formally, a Controllable Representation is one in which only the features of the state that can change as a result of the policy are captured, and all other information is excluded. The controllable features are well described by the \textit{endogenous} state of an Exogenous-MDP.

\begin{definition} (Exogenous Markov Decision Process~\citep{efroni2022provably}). An exogenous-MDP (Exo-MDP) is a Block MDP where the observation $s$ can be factored into two parts $s=(x, \xi)$ where $x\in \mathcal{X}$ is the endogenous state and $\xi \in \Xi$ is the exogenous state. The transitions of the exogenous and endogenous components of the state are independent as follows: $P(s' | s,a) = P(x' | x, a) P(\xi' | \xi)$.
\end{definition}

Methods such as \citep{rudolphlearning, islam2023agent, efroni2022provably} attempt to learn an encoder $\phi : \mathcal{S} \rightarrow \mathcal{X}$ that only captures the endogenous components of the state. Notably, ACRO~\citep{islam2023agent} learns the encoder $\phi$ by performing a multi-step inverse dynamics prediction between two states $k$ steps apart. The optimization is as follows,

\begin{equation}
\phi^\star \in \arg\max_{\phi \in \Phi} \; 
\mathbb{E}_{\substack{t \sim U(0, N) \\ k \sim U(0, K)}} 
\log \left( p\left(a_t \mid \phi(s_t), \phi(s_{t+k})\right) \right),
\end{equation}
where $N$ is the maximum length of the episode and $K$ is the time horizon of interest. A small modification to this objective, as shown in \citet{levine2024multistepinverseneed}, provably extracts the full $N$-step endogenous state. 

\subsubsection{Unifying CR}

While Controllable Representations might look different from the various paradigms discussed here, their adherence to the use of multi-step future predictability ties them back to the notion of successor measures. These methods use a behavioral policy, $\pi_\beta$, to compute multi-step controllability and learn using the successor measure based only on $\pi_\beta$, $M^{\pi_\beta}$. Methods such as \cite{rudolphlearning, levine2024multistepinverseneed} use a uniform random policy as the behavioral policy.

\begin{assumption}
    [Controllable Representations Policy Assumption] $\Pi_z = \{\pi_\beta\}$.
    \label{asm:cr3}
\end{assumption}

The inference steps of these methods also differ from those previously discussed, as they do not explicitly model $M^\pi$. Rather, they use the state compression $\phi$ as a representation for downstream RL, which defines the reward functions as $\mathcal{T} = \{ \text{All reward functions on } \mathcal{X}\}$.

Methods by~\cite{lamb2022acstate, islam2023agent,levine2024multistepinverseneed} model $P(a_t | \phi(s_t), \phi(s_{t+k}))$ using a classifier $f$. This classifier, $f$, is trying to model $\sum_{k=1}^K P(a_t | s_t, s_{t+k})$ (in the case of \cite{islam2023agent}) or $\sum_{k=1}^K p(a_t | s_t, s_{t+k}) = \sum_{k=1}^K f(\cdot ~, \cdot ~, k)$ (in case of \cite{lamb2022acstate, levine2024multistepinverseneed}. Let $F(s_t, a_t, s^+)$ be defined as the sum, $\sum_{k=1}^K p(a_t | s_t, s_{t+k})$. Further, define $M^\pi_K$ as the $K$-step undiscounted successor measure, $M^\pi_K(s, a, s^+) = \sum_{k=1}^K p(s_{t+k}=s^+ | s_t, a_t)$. Consider the following theorem, 

\begin{restatable}{theorem}{rluacro}
    Controllable Representation learning methods like \cite{lamb2022acstate, islam2023agent, levine2024multistepinverseneed}, model $M^{\pi_\beta}_K$, as $M^{\pi_\beta}_K(s, a, s^+) = \frac{F(s, a, s^+) p^{\pi_\beta}(s^+|s)}{\pi_\beta(a|s)} ~~\forall ~s \in \mathcal{S}, ~a \in \mathcal{A}, ~s^+ \in \mathcal{S}$.
    \label{th:cr1}
\end{restatable}

Theorem \ref{th:cr1} shows that using the classifier learned by Controllable Representation learning methods, it is possible to estimate a K-step undiscounted successor measure. This K-step successor measure is a result of the setting in which Controllable Representation learning algorithms operate. They assume a fixed trajectory length and a horizon of interest, which is different from the infinite-horizon setting we have been dealing with in the other paradigms. We can obtain an infinite horizon approximation by defining, $F(s_t, a_t, s^+) = \sum_{k=1}^\infty \gamma^k P(a_t | s_t, s_{t+k} = s^+)$. 

\subsection{Planning With World Models}

World Models loosely describe a wide variety of algorithms that predict future trajectories from the current state, action, and policy. These could be as simple as learning single-step dynamics models~\citep{pddm}, learning latent dynamics models~\citep{Hafner2020Dream}, or learning generative models predicting several steps in the future~\citep{ding2024diffusion}. Generally, these algorithms also model the environment reward functions along with the dynamics. This discussion focuses on the unsupervised versions of these algorithms, which learn only the dynamics and use the dynamics to infer policies given the reward function. 

\subsubsection{Mathematical Setup}

The simplest world model is a single-step dynamics model $p_\theta(s'|s, a)$ which can be used to rollout trajectories for any policy, $\pi$, as $p^\pi(\tau) = p(s_0) \Pi_t p_\theta(s_{t+1}|s_t, a_t) \pi(a_t | s_t)$. World Models could also be predicting long-term dynamics,i.e., using generative models to predict several states in the future. In either case, single-step or multi-step, world models can be trained to predict states or latent states. While a dynamics model can be trained to model the entire distribution of $p(s'|s, a)$, they are more commonly trained as generative models i.e. models that generate $s' \sim p(s'|s, a)$ or some $s_{+k} \sim \Pi_t p_\theta(s_{t+1}|s_t, a_t) \pi(a_t | s_t)$.

\subsubsection{Unifying WM}

 World Models are generative models for the distribution whose likelihood is defined using successor measures. This is investigated in  $\gamma-$discounted models~\citep{farebrother2025temporal, thakoorgpi2022}. This perspective is also related to expectation models, which predict expected next-state features for use in planning \citep{ijcai2019p506}. Successor measures provide a corresponding discounted multistep description through expected future state occupancies, while successor features represent the resulting expected discounted feature sums. We investigate the different assumptions on $\Pi_z$ and $\mathcal T$ that arise from single-step or multi-step models. The set of policies is the one that is covered by the dataset policy, $\pi_\beta$.

\begin{assumption}
    [World Models Policy Assumption] $\Pi_z = \{ \pi | \pi \ll \pi_\beta \}$ where $\ll$ represents the distribution coverage operator.
    \label{asm:wm1}
\end{assumption}
Correspondingly, the reward class is defined as, 
\begin{assumption}
    [World Models Task Assumption] $\mathcal{T} = \{ r | \pi^*(r) \ll \pi_\beta \}$, where $\pi^*(r)$ is the optimal policy for reward $r$.
    \label{asm:wm2}
\end{assumption}

Assumptions \ref{asm:wm1} and \ref{asm:wm2} are for the most general case. Recent world models~\citep {ding2024diffusion, janner2022planning} that predict several steps in the future severely restrict the policy and reward classes. With these assumptions, the unified perspective for World Models:

\begin{restatable}{theorem}{wm}
    World Models learn the generative form of $M^\pi(s, a, s^+)$ for $\pi \in \Pi_z$ as defined in Assumption \ref{asm:wm1}. The inference requires planning using samples from $M^\pi$.  
\label{th:wm}
\end{restatable}

Theorem \ref{th:wm} simply states that the distribution modeled by World Models is the same as the successor measure, and World Models simply learn a generative form of this distribution. 
The above theorem, while simple, establishes a very interesting relation. World Models are inherently model-based RL methods, while successor measures are commonly trained in a model-free way. Theorem \ref{th:wm} connects the two subfields of RL using the same mathematical structure: successor measures.

\begin{table}[t]
\centering
\small
\begin{tabularx}{\textwidth}{|p{2cm}|Y|Y|Y|}
\hline
\textbf{Algorithm Class} & \textbf{$M^\pi$ Approximation} & \textbf{Policy Space} & \textbf{Task Space} \\
\hline

GCRL & 
\small{$Q^{\pi_z}(s,a)\propto M^{\pi_z}(s,a,z)$} & 
$\Pi_z = \{ \pi_z| z \in \mathcal{G}; \pi_z \small{\text{is optimal to reach }}z\}$ & $\mathcal{T} = \{ r_z(s_t,a_t)=(1-\gamma)p(s_{t+1}=z|s_t,a_t)\}$ \\
\hline

MISL & 
\small{$M^{\pi_z}(s, s^+) = \frac{q(z|s^+, s)p(s^+|s)}{(1 - \gamma)p(z)}$} & $\Pi_z = \{ \pi_z| z \in \mathcal{Z}$ i.e. $\pi_z$ is a  skill discovered by MISL $\}$ &
$\mathcal{T} = \{ r \mid \pi^*(r) \in \{\pi_z\} \}$ \\
\hline

SF & 
\small{$M^{\pi_z}(s, a, s^+) = \psi(s, a, z) (\bm{\phi}^\top\bm{\phi})^{-1}\bm{\phi}^\top(s^+)$} &  $\Pi_z = \{ \pi_z ~| ~\pi_z $ is optimal for the reward $ r(s) = \phi(s)^\top z\}$ &
$\mathcal{T} = \{\mathbf{r} | \mathbf{r} = \bm{\phi} z$ for some $z \in \mathbb{R}^d\}$ \\
\hline

PSM & 
\small{$M^{\pi_z}(s, a, s^+) = \sum_i^d \phi_i(s, a, s^+) w^\pi_i + b(s, a, s^+)$} & $\Pi_z = \{ \pi_z ~|~ \pi_z = Uniform(z + hash(obs))$, $z \in [0, 2^h] \cap \mathbb I \}$ &
$\mathcal{T} = $ {Any reward}  \\
\hline

Lap & 
\small{$M^{\pi_U}(s, s^+) = \bm{\phi} w$} & $\Pi_z =\{ \pi_z | \bm{V^{\pi_{z}}} = \bm{\phi}^\top w ~\text{for} ~ w \in \mathbb{R}^d, \mathbf{r_z}=\mathbbm{1}_{s=z}\}$ &
$\mathcal{T} = \{$ Any $r$ for which $V^* \in$ convex hull of $V^{aux} \}$  \\
\hline

CR & 
\small{$M^{\pi_\beta}_K(s, a, s^+) = \frac{f(a| s, s^+) p(s^+ | s)}{\pi_\beta(a|s)} $} & $\Pi_z = \{\pi_\beta\}$ &
$\mathcal{T} = $ {Any reward}   \\
\hline

World Model & \small{$M^\pi(s, a, s^+)$ is a generative model} &$\Pi_z = \{ \pi | \pi \ll \pi_\beta \}$ & $\mathcal{T} = $ {Any reward covered by $\pi_\beta$}  \\
\hline
\end{tabularx}
\vspace{0.1cm}
\caption{Comparison of Unsupervised Reinforcement Learning Methods}
\label{tab:unify}
\vspace{-0.5cm}
\end{table}

\vspace{-10pt}
\section{Trade-offs of Various URL paradigms}
\label{sec:takeaway1}
\vspace{-5pt}

In the previous section, we demonstrated the unification of various URL paradigms into the successor-measure-based framework. We identified (a) the policy class assumption, (b) the reward class assumption, and (c) the approximation of the successor measure learned by them. These paradigms also use various inference strategies that depend on these three choices. Table~\ref{tab:unify} summarizes these for all the discussed URL paradigms. 

Before we demonstrate the novel algorithms obtained by combining these paradigms, we highlight their strengths and weaknesses. In this article, we aim to show that no single paradigm is optimal. Some paradigms may produce high-performing policies over a large set of downstream tasks, but at the cost of inference efficiency. While we empirically show this trade-off in the next section, we identify the strengths and weaknesses of these methods as a direct consequence of their assumptions and approximations. Table~\ref{tab:proscons} summarizes the strengths and weaknesses of these paradigms. 

   \begin{table}[h!]
\centering
\small
\begin{tabularx}{\textwidth}{|p{2.5cm}|X|X|}
\hline
\textbf{Algorithm Class} & \textbf{Pros} & \textbf{Cons}\\
\hline

GCRL & 
\begin{itemize}[leftmargin=*]
    \item Inference is direct (instantaneous). 
    \item Pretraining is easy to optimize.
\end{itemize} & \begin{itemize}[leftmargin=*]
    \item $\mathcal{T}$ is restricted to only goal conditioned rewards.
\end{itemize} \\
\hline

MISL & 
\begin{itemize}[leftmargin=*]
\item Allows for simultaneous training of policy and representation.
\item Good for online exploration.
\end{itemize}
 & \begin{itemize}[leftmargin=*]
 \item Does not explicitly model $M^\pi$ so inference is difficult.
 \item $\Pi_z$ and $\mathcal{T}$ are often restricted.
 \end{itemize}\\
\hline

SF & 
\begin{itemize}[leftmargin=*]
\item Rapid inference.
\item $\mathcal{T}$ is large and expressive.
\item Learns $M^\pi$ for large $\Pi_z$.
\end{itemize} & \begin{itemize}[leftmargin=*]
\item Requires a good choice of original features. 
\item Requires good coverage in data.
\end{itemize}\\
\hline

PSM & 
\begin{itemize}[leftmargin=*]
\item $\mathcal{T}$ is large and expressive
\item Represents $M^\pi$ directly for a large $\Pi_z$ set.
\end{itemize} & 
\begin{itemize}[leftmargin=*]
\item Representing $M^\pi$ for all policies is tough so pretraining is involved and requires coverage.
\end{itemize}\\
\hline

PVF & 
\begin{itemize}[leftmargin=*]
\item The learned spaces are often intuitive to interpret.
\end{itemize}& \begin{itemize}[leftmargin=*]
\item Policy inference is inefficient.
\end{itemize}\\
\hline

Controllable Rep. & 
\begin{itemize}[leftmargin=*]
\item Representing $p(a|s, s^{+})$ is often much easier than representing $p(s^{+}|s, a)$. 
\end{itemize}& \begin{itemize}[leftmargin=*]
\item Inference is involved and inefficient.
\end{itemize}\\
\hline

World Model &
\begin{itemize}[leftmargin=*]
\item Pretraining is simple.
\end{itemize}& \begin{itemize}[leftmargin=*]
\item Policy inference requires planning which can be costly. 
\end{itemize}\\
\hline
\end{tabularx}
\vspace{0.1cm}
\caption{Pros and Cons of Unsupervised Reinforcement Learning Methods}
\label{tab:proscons}
\vspace{-0.5cm}
\end{table}

\section{Empirical Analysis}
\label{sec:takeaway}

In this section, we empirically demonstrate the theoretical insights from the framework and the introduced formalism. We describe the recipe for systematically constructing new algorithms using our formalism. Our experiments in both discrete and continuous settings validate this claim and derive performant algorithms by combining several of these paradigms. The best algorithm in terms of both performance and efficiency is obtained by combining PSM (and SF) with World Models. Our experiments focus on two major studies, 

\begin{enumerate}
    \item We empirically show the trade-off between the performance of a paradigm, i.e., its ability to produce optimal policies over a wide variety of tasks, and the efficiency of its policy optimization. 

    \item We demonstrate algorithms derived by cross-combining these paradigms using our framework and show how our formalism can predict their performance. 
\end{enumerate}

We choose two environmental settings to perform our experiments: a discrete four-room gridworld and the continuous DM Control suite. 

\textbf{Four-room Gridworld: }The four-room gridworld is inspired by prior work \citep{fb, agarwal2024proto}. We build off the publicly available codebase: \url{https://github.com/facebookresearch/controllable_agent}. The gridworld is $11 \times 11$, partitioned into four rooms with openings in the walls to traverse from one room to the other. We use the one-hot encoding of the state, which makes the state $ 121$-dimensional. There are five actions at every state, $\{stay, up, down, left, right\}$. All our experiments are offline, and each algorithm has access to a dataset containing all transitions of the reward-free four-room environment. We chose this domain to create a wide set of tasks to analyze the performance of the various algorithm families. We have two types of tasks: \textit{Goal-Conditioned} and \textit{RNI (Random Network Indicator) generated}.

\begin{wrapfigure}[17]{r}{0.4\textwidth}  
  \centering
  \includegraphics[width=0.38\textwidth]{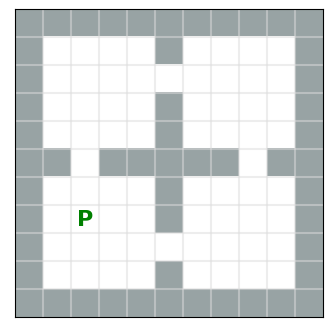}
  \caption{Example Goal-Condition- ed Task}
  \label{fig:gc}
\end{wrapfigure}

\textit{Goal-Conditioned: } As the name suggests, the task consists of the agent reaching a goal. The episode length is fixed to be 100, i.e., it does not end upon reaching the goal, and the agent executes as if in an infinite horizon setting. (Example Figure \ref{fig:gc}).

\textit{RNI Generated: } Prior work \citep{pvn} used a random network indicator to generate arbitrary auxiliary tasks. The smoothness of a randomly initialized neural network does not permit entirely random rewards, yet it still substantially covers the space of rewards. For each task instantiation, we initialize a random neural network $f$ that takes in the state $s$ and assigns it a set based on a threshold. 

\begin{equation}
    r(s) = \begin{cases}
    1.0 , \quad f(s) + b_1 \geq 0   \\
    -1.0 , \quad f(s) + b_2 \leq 0  \\
    0.0 , \quad \text{otherwise}.
    \end{cases}
\end{equation}

\begin{wrapfigure}[15]{r}{0.4\textwidth}  %
  \centering
  \includegraphics[width=0.38\textwidth]{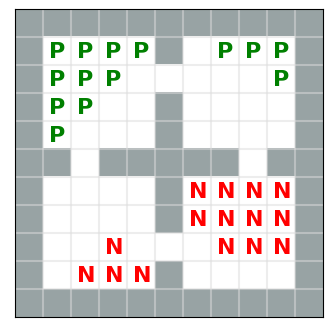}
  \vspace{-10pt}
  \caption{Example RNI Task}
  \label{fig:rni}
\end{wrapfigure}

The thresholds $b_1$ and $b_2$ are obtained using expectile regression to allow $20\%$ of states to have a reward of $1.0$ and $20\%$ of states to have a reward of $-1.0$. Like Goal-Conditioned tasks, the episode length for this task is also set to 100. (Example Figure \ref{fig:rni}).

\textbf{Continuous Control: } We use the DM Control Suite~\citep{tassa2018deepmindcontrolsuite} as a continuous control benchmark to evaluate our framework. We focus on \textit{Walker, Cheetah} and \textit{Quadruped} environments. For the \emph{Reward-Free} phase, we use the ExoRL dataset~\citep{yarats2022exorl} which consists of several datasets collected using diverse exploration strategies. Following prior work~\citep{agarwal2024proto, jajoo2026regularized}, we use datasets collected using RND~\citep{burdaexploration}. 
 We build our code on top of \url{https://github.com/facebookresearch/metamotivo}. 

We investigate the same policy inference strategies with diverse \textit{Reward-Free} objectives. We also compare against the Direct SM-based methods, which approximate the successor measure most accurately.

 \textbf{Algorithms: } We have discussed seven paradigms in detail and unified them into our successor-measure-based framework. Our experiments focus on these paradigms as well as a number of algorithms that can be created by combining them (Section \ref{sec:cc}). For each paradigm, we implement it using similarly sized models (not exactly the same size, as the inputs and outputs often differ across paradigms). We implement GCRL as goal-conditioned double Q-learning~\citep{doubleql}, MISL using DIAYN \citep{daiyn}, and Successor Features using Forward Backward Representation \citep{fb}. We implement PSM as proposed in \cite{agarwal2024proto} and Laplace Representations as Proto Value Functions~\citep{pvf_icml}. 
 We implement ACRO~\citep{islam2023agent} for Controllable Representations. We implement World Models as simple dynamics models that predict the next state given the current state and action. Policy inference in them is done by using them to generate interactions for the double Q-learning agent. In the continuous domain, we move from double Q-learning to TD3~\citep{fujimoto2018addressing}, while most other algorithms remain the same. 
 
\subsection{Performance vs. Efficiency Trade-offs}

\begin{wrapfigure}[21]{l}{0.65\textwidth}
\centering
\vspace{-8pt}
  \includegraphics[width=0.64\textwidth]{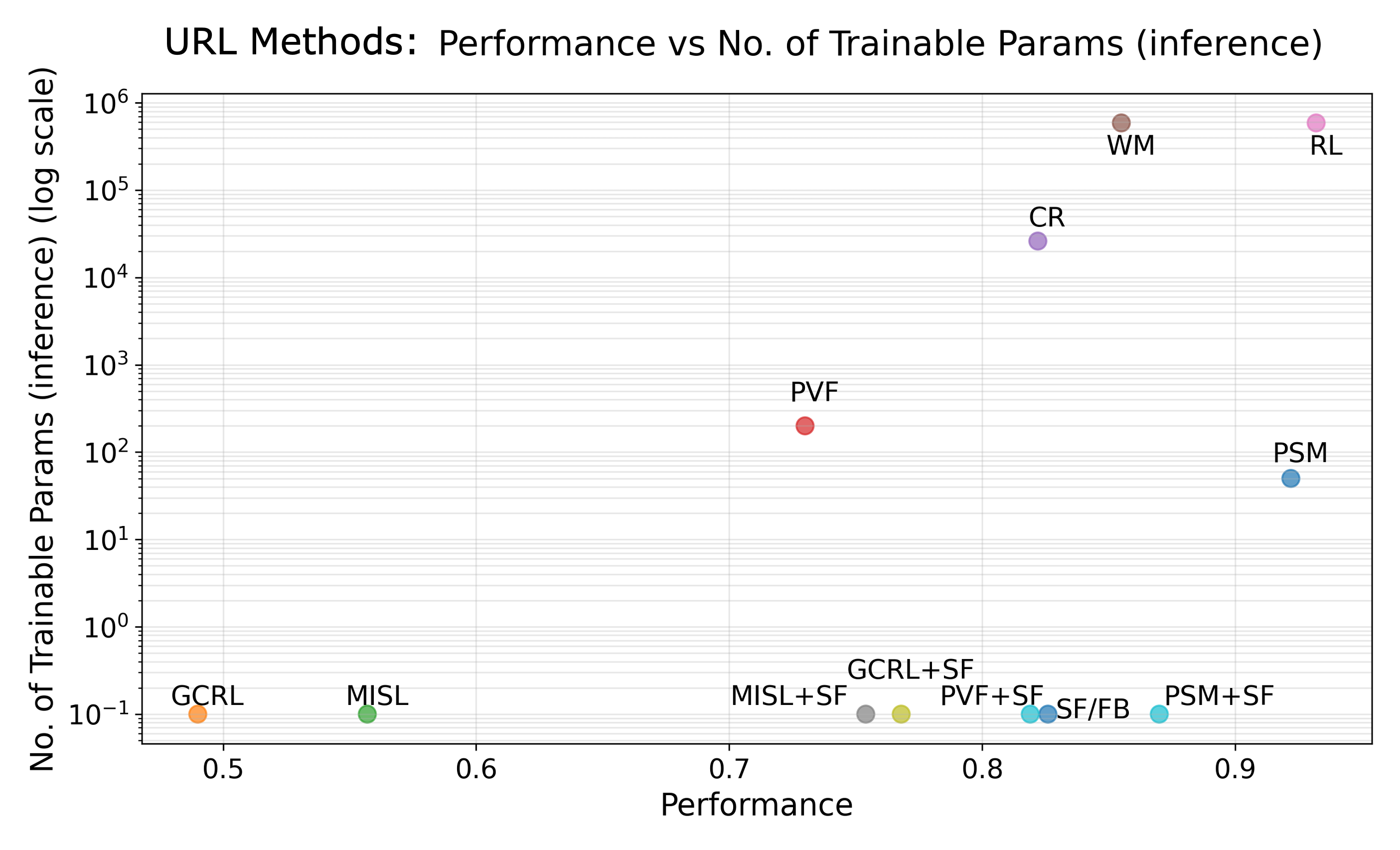}
  \vspace{-5pt}
  \caption{\small{A \textbf{Pareto Frontier} for URL: Performance vs training cost (the number of training parameters during the \textit{Reward-Based} phase) between different URL formulations. We computed these in a four-room environment across a variety of tasks. The methods at the bottom right provide the best trade-off between performance and efficiency. Detailed performance provided in Appendix \ref{sec:exp}.}}
  \label{fig:url}
\end{wrapfigure}

We have discussed how the choices of $\Pi_z$ and $\mathcal{T}$ affect the algorithmic paradigms. In this analysis, we take a closer look at how these choices affect the paradigms' performance and efficiency. The goal of any URL algorithm is to produce optimal policies for a wide distribution of tasks in the most efficient way. Hence, the performance of a URL paradigm is the mean performance over the distribution of tasks in the suite. Efficiency during policy inference can be measured in many ways, such as sample efficiency, computational efficiency, runtime, etc. Some methods are good in one but worse in the other. For instance, world models have good sample efficiency because they can imagine rollouts during policy inference, but they lack computational efficiency because the search still needs to be performed. We use \textit{the number of trainable parameters during inference} as a proxy for efficiency. In general, the fewer trainable parameters, the higher the efficiency. Note that this might not be true in all cases.

\textbf{Key Empirical Observations: } Figure~\ref{fig:url} plots the various paradigms along the performance and efficiency axes. It also plots some combinations of paradigms, which we discuss in detail in the next section. The paradigms seem to lie on a Pareto Frontier. GCRL has the lowest performance as it can solve only goal-conditioned tasks, but arguably is the most efficient algorithm. The other extreme is full RL, with no representation learning and no \emph{Reward-Free} phase. It can produce the optimal policy for all tasks but is the most inefficient. While MISL may seem to have a larger $\Pi_z$, \cite{eysenbach2021information} established that $\Pi_z$ has at most $|\mathcal{S}|$ policies, and \cite{variational_gcrl} talked about some connections to GCRL. Naturally, the performance of MISL is similar to GCRL on these tasks, although it performs better as it is not restricted to goal-conditioned tasks. While, in terms of the number of trainable parameters during inference, MISL has very good efficiency, here we infer through a search in $\Pi_z$, finding the optimal policy for each reward. Proto-Value Functions (Laplace Representations) and SF methods are in a similar performance range, but SF methods are more efficient because they have a closed-form solution for linear regression, while methods like PVF rely on Least Squares Policy Iteration(LSPI)~\citep{lspi}. PSM performs slightly better than SF methods at the cost of some inference compute. Methods like WM, CR, and RL are more expensive as they need to perform RL updates during inference but perform better than most URL paradigms. While WM (World Models) have a very good sample efficiency during inference, our efficiency metric measures computational efficiency.  We also provide detailed performance numbers and wall-clock times in Appendix \ref{sec:exp}.

 \textbf{Key Takeaways: }The performance depends on how accurately $M^\pi(s, a, s^+)$ is estimated and the capacity of the policy class $\Pi_z$, i.e., whether the desired performant policy exists in $\Pi$. The efficiency of policy inference depends on the cost of computing $\sum_{s^+}M^\pi(s, a, s^+) r(s^+)$ and of search in $\Pi$. We analyze the different algorithm families empirically along both axes. In general, improving performance requires sacrificing efficiency. GCRL is the most efficient but least performant, while RL is most performant but the least efficient. There are two key observations from this plot. Adding compute during inference, in general, leads to better performance. Within similar inference cost, the methods with more diverse and large $\Pi_z$, $\mathcal{T}$, and more accurate representations for $M^\pi(s, a, s^+)$ perform better. 

\subsection{Novel Algorithm Design by Combining URL Paradigms}
\label{sec:cc}

\begin{figure}[h]
\centering
  \includegraphics[width=0.98\textwidth]{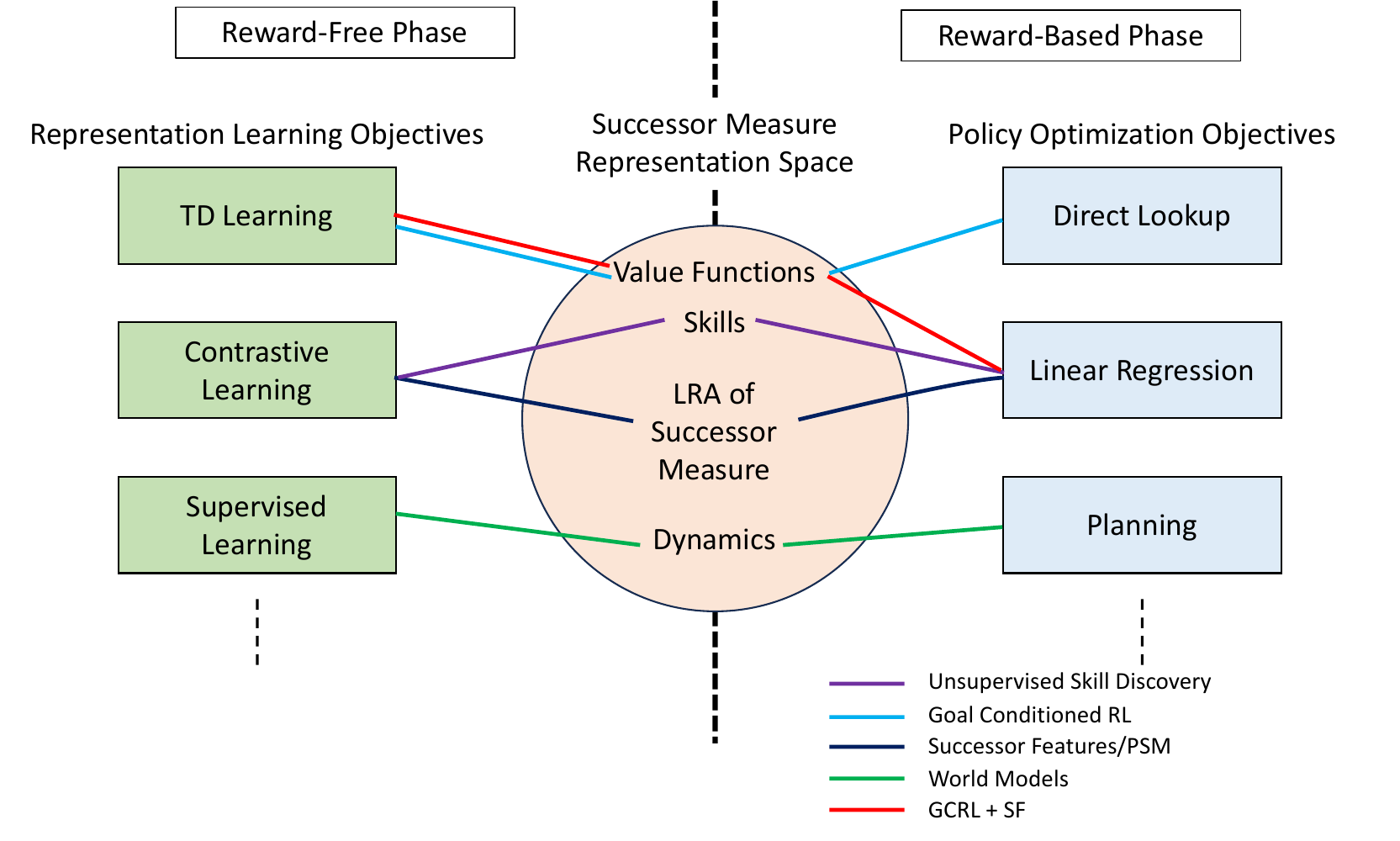}
  \vspace{-5pt}
  \caption{\small{\textbf{Algorithm Design using the unified framework for Unsupervised RL}: Using the unified framework through the successor measure, different URL algorithms can be seen as instantiations of the framework with specific design choices. }}
  \vspace{-25pt}
  \label{fig:rlu_main2}
  \end{figure}

    The unified framework frames each algorithm as a series of design choices for the \textit{Reward-Free} and \textit{Reward-Based} phases, as shown in Figure \ref{fig:rlu_main2}. A direct application of this framework is to combine the design choices of various algorithms to develop novel algorithms. 
    While some of these combinations have been explored in these works, CSF $\rightarrow$ MISL + SF \citep{zheng2025can} and HILP $\rightarrow$ GCRL + SF \citep{park2024foundationpolicieshilbertrepresentations}, many cross-combinations remain unexplored. More importantly, how do we know which combinations will yield performant methods? Can we predict anything about these combinations? Can we use this framework to formalize this algorithm creation?

    Each paradigm makes four major decisions, as highlighted in Tables~\ref{tab:design_decisions} and \ref{tab:unify}. These are the policy class $\Pi_z$, the task space $\mathcal{T}$, the approximation of the successor measure $M^\pi$, and the inference strategy. Naturally, all these choices are not independent. If a larger $\mathcal{T}$ is assumed, a large and diverse enough $\Pi_z$ is needed. To represent successor measures for a large $\Pi_z$, and to search the space efficiently, inductive biases are added to the representation of successor measures. Finally, the inference strategy depends on this very representation of successor measures. The accuracy required of the representation depends on how it is used during inference. Some paradigms have inference methods, such as planning, that require sufficiently accurate predictions about future occupancies and successor measures, while others, like encoder-based RL, depend on the information retained for downstream control. 

    \begin{wrapfigure}[16]{l}{0.64\textwidth}
\centering
\vspace{-8pt}
  \includegraphics[width=0.63\textwidth]{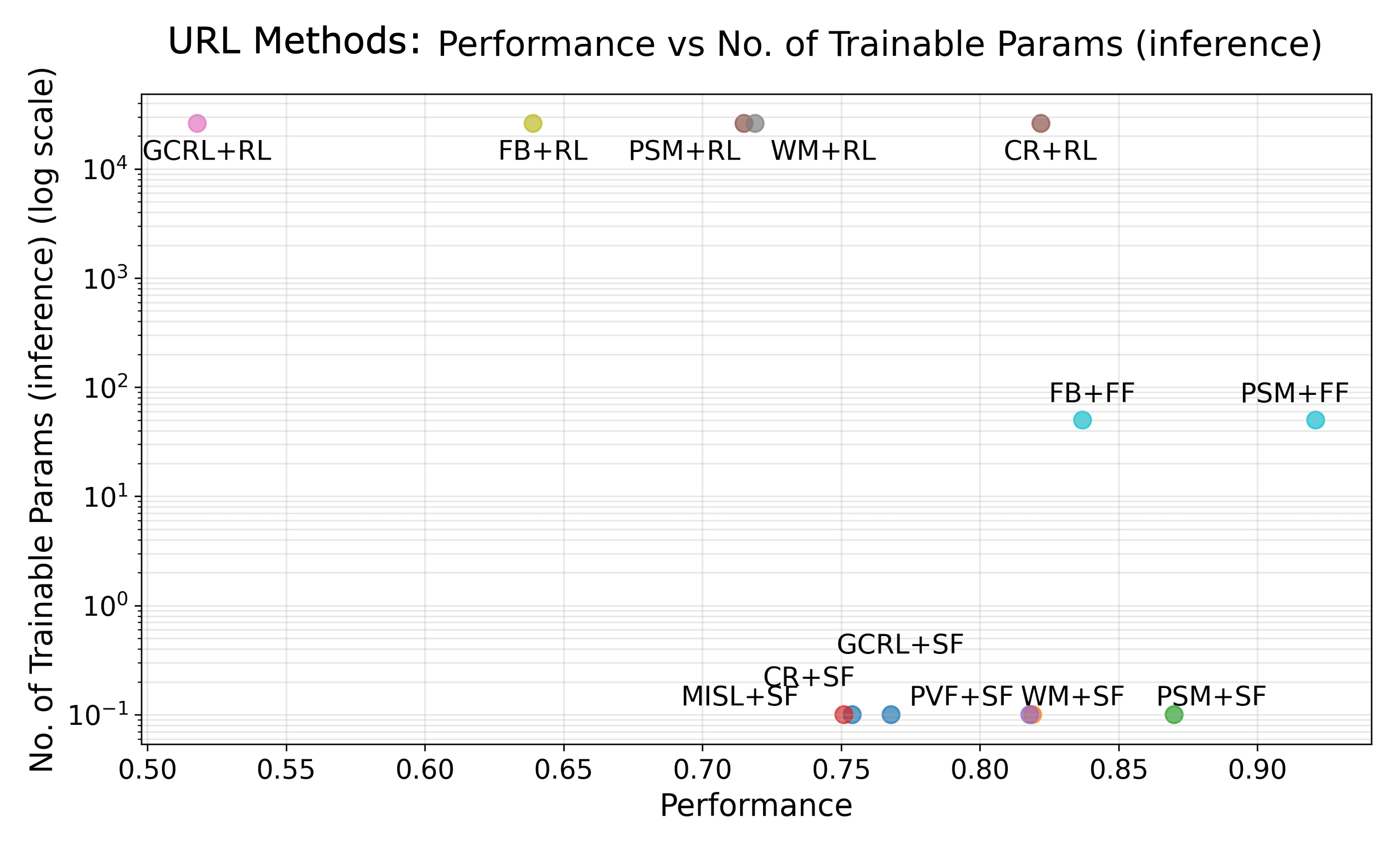}
  \vspace{-5pt}
  \caption{\small{Performance vs training cost (the number of training parameters during the \textit{Reward-Based} phase) for different cross-combinations.}}
  \label{fig:url_cc}
\end{wrapfigure}

    We perform a detailed comparison with several such combinations on the same experimental setup. We do this by applying three different \textit{Reward-Based} strategies lying at the different ends of the spectrum of efficiency, and combine them with the representation learning elements of GCRL, FB, PSM, World Models, and controllable representations. The \emph{Reward-Based} strategies are chosen with a large $\mathcal{T}$. Specifically, we choose, 
    
    \textit{SF-based policy inference: } Policy inference with Successor Features utilizes linear regression, which has a closed-form solution. Thus, this method is the most computationally efficient. However, learning the successor features incurs additional cost during the \textit{Reward-Free} phase, where, in addition to the representative method's objective, the corresponding Successor Features for a wide set of policies must be learned.

\textit{RL-based policy inference: } This inference strategy refers to using the state abstractions from the \textit{Reward-Free} phase as state encoders to parameterize policies and value functions for downstream RL. For some representative methods, the state abstractions may not be directly apparent, but each method has its own way of compressing the state space. RL-based policy inference is the most computationally expensive, as it requires a large number of samples and computations for RL optimization. However, using this inference with the learned representations remains more efficient than RL from scratch due to compressed state representations.

\textit{Fast Finetuning: } This policy inference strategy combines policy optimization with planning and is inspired by Generalized Policy Iteration and \cite{farebrother2025temporal}. Given a task, we infer its corresponding policy using a fast inference technique such as the one used by SFs or PSM. Then, policies in the neighborhood of the inferred policy (in the latent space) are evaluated for the given task, and the most performant policy is chosen. Naturally, this method depends on accurate successor measure estimates from the corresponding method and on the availability of fast evaluation/policy inference. The Fast Finetuning inference strategy adds some computational complexity at policy inference in the hope of obtaining a more performant policy.

 \textbf{Key Empirical Observations: }In Figure~\ref{fig:url_cc}, we plot these combinations along the same performance vs. efficiency axes. The \textit{RL Inference} strategy will have the largest and widest task space. Naturally, methods like GCRL, which have a small policy class, will underperform when combined with RL. On the other hand, methods like FB, PSM, and WM assume larger policy classes and produce better-performing combinations. CR performs best when combined with RL, which is due to the behavioral policy, in this case, being a uniform policy over all actions (other policies being covered in it). Also, as discussed, policy and task spaces are not the only assumptions made by the paradigms. Assumptions about the representation of successor measures and the inference strategy also guide algorithm performance. As a result, CR performs well when combined with the \textit{RL Inference} strategy, as the representation was designed for this inference strategy. 
 Methods with more restricted policy class assumptions, such as GCRL, MISL, and CR, underperform compared to PVF, WM, and PSM. A similar trend is seen with \textit{SF Inference}, where PVF, PSM, and WM are the three best-performing combinations with \emph{SF Inference}. Interestingly, some \emph{Reward-Free} methods work better with \textit{SF Inference} than with \textit{RL Inference}. These \emph{Reward-Free} objectives produce representations that are accurate for estimating successor measures but, in this domain, do not have the best representations for \textit{RL Inference}. Finally, combinations of PSM and FB with \textit{Fast Finetuning} are the most performant among all the combinations. Some of the combinations are also plotted in Figure \ref{fig:url} on the Pareto Frontier.  

 \textbf{Key Takeaways: } A direct result of our unified framework is the formalization of the $\Pi_z$ and $\mathcal{T}$ assumptions made by the paradigms. While these are useful for understanding their performance-efficiency trade-offs, they are particularly useful in providing a systematic way to combine paradigms. A combined algorithm will work well on a task if it is present in the algorithm's distribution of tasks $\mathcal{T}$. Moreover, the desired policy should be available in $\Pi_z$, which is provided by the paradigm used during pretraining. The three inference strategies chosen for the combinations have very large $\mathcal{T}$, and would naturally work well with paradigms having a diverse and large $\Pi_z$. So, methods like WM, FB, and PSM produce performant combinations with these various inference strategies. The \textit{Fast-Finetuning} strategy combined with FB and PSM performs the best across these tasks and is also efficient during inference. Not all combinations are simply governed by the choices of $\Pi_z$ and $\mathcal{T}$. Another important factor is the approximation of $M^\pi(s, a, s^+)$. If the inference paradigm relies on an accurate representation of $M^\pi(s, a, s^+)$ but the pretraining paradigm does not produce one, the combined algorithm will perform poorly, and vice versa. This explains why the combination of CR with RL does better than methods like FB, PSM, or WM with RL. 

\begin{sidewaystable}
\centering
\scriptsize
\setlength{\tabcolsep}{4pt}
\begin{tabularx}{\textwidth}{|
p{0.5cm}|
p{2.0cm}|
YY|
YY|
YYYY|}
\hline

\multirow{2}{*}{\textbf{Env}} &
\multirow{2}{*}{\textbf{Task}} &
\multicolumn{2}{c|}{\textbf{Direct SM-based}} &
\multicolumn{2}{c|}{\textbf{Fast Finetuning}} &
\multicolumn{4}{c|}{\textbf{SF Inference}} \\
\cline{3-10}

 & &
\textbf{FB} & \textbf{PSM} &
\textbf{FB} & \textbf{PSM} &
\textbf{PVF} & \textbf{MISL} & \textbf{GCRL} & \textbf{WM} \\
\hline

\multirow{5}{*}{\rotatebox{90}{\textbf{Walker}}}
& Stand & {\tiny 927.99 $\pm$ 14.28} & {\tiny 946.50 $\pm$ 11.62} & {\tiny 890.21 $\pm$ 56.39} & {\tiny 928.58 $\pm$ 46.81} & {\tiny 393.72 $\pm$ 93.74} & {\tiny 718.06 $\pm$ 38.75} & {\tiny 620.17 $\pm$ 52.59} & {\tiny 853.45 $\pm$ 10.53}  \\
& Run   & {\tiny 344.97 $\pm$ 26.76} & {\tiny 356.71 $\pm$ 19.74} & {\tiny 388.57 $\pm$ 72.95} & {\tiny 382.75 $\pm$ 38.20} &  {\tiny 103.65 $\pm$ 88.42} & {\tiny 363.28 $\pm$ 55.52} & {\tiny 127.12 $\pm$ 35.84} & {\tiny 291.67 $\pm$ 25.69}  \\
& Walk  & {\tiny 885.77 $\pm$ 4.60} & {\tiny 875.50 $\pm$ 21.66} & {\tiny 901.40 $\pm$ 21.20}  & {\tiny 899.05 $\pm$ 40.77} & {\tiny 465.75 $\pm$ 105.71} & {\tiny 683.70 $\pm$ 42.41} & {\tiny 428.27 $\pm$ 20.31}  & {\tiny 689.26 $\pm$ 11.10}  \\
& Flip  & {\tiny 328.24 $\pm$ 25.10}& {\tiny 607.18 $\pm$ 34.00} & {\tiny 310.34 $\pm$ 34.09} & {\tiny 655.19 $\pm$ 82.76} &  {\tiny 68.84 $\pm$ 30.25} & {\tiny 380.21 $\pm$ 48.44} & {\tiny 288.25 $\pm$ 48.44} & {\tiny 461.28 $\pm$ 24.10} \\
\cline{2-10}
& \textbf{Average} & {\tiny 621.74 $\pm$ 16.82} & {\tiny 696.48 $\pm$ 14.69} & {\tiny 622.63 $\pm$ 42.33} & {\tiny 716.39 $\pm$ 48.24} & {\tiny 257.99 $\pm$ 57.32} & {\tiny 536.32 $\pm$ 18.48}  & {\tiny 365.95 $\pm$ 23.48} & {\tiny 573.92 $\pm$ 17.49}\\
\hline

\multirow{5}{*}{\rotatebox{90}{\textbf{Cheetah}}}
& Run           & {\tiny 137.50 $\pm$ 23.01} & {\tiny 175.66 $\pm$ 22.86} & {\tiny 132.91 $\pm$ 38.71} & {\tiny 310.38 $\pm$ 89.37} &  {\tiny 216.34 $\pm$ 15.83} & {\tiny 105.52 $\pm$ 21.54} & {\tiny 59.21 $\pm$ 24.82} & {\tiny 155.12 $\pm$ 42.59} \\
& Run Backward  & {\tiny 190.35 $\pm$ 26.64} & {\tiny 237.67 $\pm$ 20.40} & {\tiny 178.52 $\pm$ 63.30} & {\tiny 344.73 $\pm$ 52.94}  & {\tiny 196.90 $\pm$ 25.10} & {\tiny 183.83 $\pm$ 62.77} & {\tiny 48.92 $\pm$ 16.37} & {\tiny 291.26 $\pm$ 32.54} \\
& Walk          & {\tiny 544.03 $\pm$ 61.69} & {\tiny 690.08 $\pm$ 36.49} & {\tiny 587.49 $\pm$ 70.59} & {\tiny 710.28 $\pm$ 63.25} & {\tiny 507.45 $\pm$ 69.20} & {\tiny 468.55 $\pm$ 82.25} & {\tiny 330.38 $\pm$ 10.51} & {\tiny 608.25 $\pm$ 28.54} \\
& Walk Backward & {\tiny 870.64 $\pm$ 66.09} & {\tiny 968.71 $\pm$ 10.14} & {\tiny 920.11 $\pm$ 48.42} & {\tiny 965.84 $\pm$ 29.32} & {\tiny 739.86 $\pm$ 48.33} & { \tiny 777.04 $\pm$ 182.88} & {\tiny 322.21 $\pm$ 43.59} & {\tiny 910.85 $\pm$ 8.24} \\
\cline{2-10}
& \textbf{Average} & {\tiny 435.63 $\pm$ 43.78} & {\tiny 518.03 $\pm$ 22.47} & {\tiny 454.76 $\pm$ 50.32} & {\tiny 582.81 $\pm$ 52.39} & {\tiny 415.14 $\pm$ 35.24} & {\tiny 383.73 $\pm$ 74.74} & {\tiny 190.18 $\pm$ 21.31} & {\tiny 491.37 $\pm$ 24.10} \\
\hline

\multirow{5}{*}{\rotatebox{90}{\textbf{Quadruped}}}
& Stand & {\tiny 647.27 $\pm$ 62.48} & {\tiny 842.86 $\pm$ 15.60} & {\tiny 676.15 $\pm$ 78.66 } & {\tiny 856.15 $\pm$ 24.57} & {\tiny 857.72 $\pm$ 12.41} & {\tiny 220.99 $\pm$ 15.64} & {\tiny 420.84 $\pm$ 14.21} & {\tiny 920.82 $\pm$ 11.21} \\
& Run   & {\tiny 269.04 $\pm$ 14.90} & {\tiny 431.77 $\pm$ 42.57} & {\tiny 352.53 $\pm$ 90.52} & {\tiny 432.53 $\pm$ 78.83} & {\tiny 420.78 $\pm$ 24.64} & {\tiny 97.10 $\pm$ 11.13} & {\tiny 232.24 $\pm$ 15.30} & {\tiny 418.08 $\pm$ 41.95} \\
& Walk  & {\tiny 383.38 $\pm$ 67.91} & {\tiny 603.97 $\pm$ 14.90} & {\tiny 450.01 $\pm$ 101.20} & {\tiny 580.01 $\pm$ 18.39} & {\tiny 509.26 $\pm$ 20.11} & {\tiny 33.01 $\pm$ 13.25} & {\tiny 204.14 $\pm$ 32.10} & {\tiny 440.49 $\pm$ 23.94} \\
& Jump  & {\tiny 453.49 $\pm$ 41.26} & {\tiny 596.37 $\pm$ 47.91} & {\tiny 495.29 $\pm$ 40.34} & {\tiny 635.29 $\pm$ 96.25} & {\tiny 614.14 $\pm$ 19.68} & {\tiny 71.49 $\pm$ 23.24} & {\tiny 340.81 $\pm$ 19.48} & {\tiny 683.29 $\pm$ 15.53} \\
\cline{2-10}
& \textbf{Average} & {\tiny 438.30 $\pm$ 38.59} & {\tiny 618.74 $\pm$ 29.18} & {\tiny 493.50 $\pm$ 68.30} & {\tiny 625.99 $\pm$ 42.58} & {\tiny 600.48 $\pm$ 16.30} & {\tiny 105.65 $\pm$ 6.01} & {\tiny 299.51 $\pm$ 20.24} & {\tiny 615.67 $\pm$ 19.24} \\
\hline

\end{tabularx}

\vspace{0.5cm}

\begin{tabularx}{\textwidth}{|
p{1.0cm}|
p{2.3cm}|
YYYYY|
YY|Y|}
\hline

\multirow{2}{*}{\textbf{Env}} &
\multirow{2}{*}{\textbf{Task}} &
\multicolumn{5}{c|}{\textbf{RL Inference}} &
\multicolumn{2}{c|}{\textbf{Not SM-based}} &
\multirow{2}{*}{\textbf{Full RL}}\\
\cline{3-9}

 & &
\textbf{FB} & \textbf{PSM} & \textbf{PVF} & \textbf{MISL} & \textbf{WM} 
& \textbf{Ortho} & \textbf{AE} & \\
\hline

\multirow{5}{*}{\rotatebox{90}{\textbf{Walker}}}
& Stand  & {\tiny 957.52 $\pm$ 6.76 } & {\tiny 951.36 $\pm$ 11.84} & {\tiny 962.39 $\pm$ 9.0} & {\tiny 668.49 $\pm$ 104.09} & {\tiny 839.20 $\pm$ 41.13} & {\tiny 836.84 $\pm$ 23.40} & {\tiny 858.39 $\pm$ 19.57} & {\tiny 982.31 $\pm$ 2.39} \\
& Run    & {\tiny 497.75 $\pm$ 38.91} & {\tiny 558.10 $\pm$ 13.39} & {\tiny 493.55 $\pm$ 46.30} & {\tiny 138.76 $\pm$ 23.71} & {\tiny 333.55 $\pm$ 13.91} & {\tiny 400.19 $\pm$ 9.70} & {\tiny 411.01 $\pm$ 29.33} & {\tiny 759.09 $\pm$ 13.51} \\
& Walk   & {\tiny 947.65 $\pm$ 8.18 } & {\tiny 935.60 $\pm$ 4.30 } & {\tiny 583.19 $\pm$ 230.42} & {\tiny 355.38 $\pm$ 68.31} & {\tiny 713.67 $\pm$ 112.94} & {\tiny 802.60 $\pm$ 19.57} & {\tiny 602.86 $\pm$ 434.23} & {\tiny 977.10 $\pm$ 1.89} \\
& Flip   & {\tiny 898.96 $\pm$ 16.01} & {\tiny 903.20 $\pm$ 17.05} & {\tiny 495.89 $\pm$ 142.43} & {\tiny 265.35 $\pm$ 65.38} & {\tiny 533.02 $\pm$ 20.29} & {\tiny 387.91 $\pm$ 93.31} & {\tiny 486.44 $\pm$ 182.27} & {\tiny 820.42 $\pm$ 8.41} \\
\cline{2-10}
& \textbf{Average} & {\tiny 825.47 $\pm$ 13.36} & {\tiny 837.07 $\pm$ 4.90} &  {\tiny 633.75 $\pm$ 96.99} & {\tiny 357.00 $\pm$ 62.66} & {\tiny 604.86 $\pm$ 31.26} & {\tiny 606.88 $\pm$ 26.53} & {\tiny 589.67 $\pm$ 153.46} & {\tiny 884.73 $\pm$ 5.20}\\
\hline

\multirow{5}{*}{\rotatebox{90}{\textbf{Cheetah}}}
& Run           & {\tiny 454.82 $\pm$ 3.38 } & {\tiny 452.04 $\pm$ 73.34} & {\tiny 252.29 $\pm$ 26.57} & {\tiny 52.92 $\pm$ 12.42} & {\tiny 150.60 $\pm$ 17.82} & {\tiny 185.18 $\pm$ 46.32} & {\tiny 294.02 $\pm$ 43.67} & {\tiny 809.42 $\pm$ 4.94} \\
& Run Backward  & {\tiny 364.63 $\pm$ 73.43} & {\tiny 435.88 $\pm$ 22.85} & {\tiny 337.71 $\pm$ 32.99} & {\tiny 119.21 $\pm$ 67.98} & {\tiny 273.39 $\pm$ 35.14} & {\tiny 214.68 $\pm$ 18.94} & {\tiny 273.75 $\pm$ 31.01} & {\tiny 522.81 $\pm$ 14.59}\\
& Walk          & {\tiny 911.72 $\pm$ 35.23} & {\tiny 929.94 $\pm$ 50.15} & {\tiny 829.60 $\pm$ 164.75} & {\tiny 352.83 $\pm$ 57.04} & {\tiny 506.99 $\pm$ 91.85} & {\tiny 632.31 $\pm$ 162.76} & {\tiny 690.83 $\pm$ 60.68} & {\tiny 985.69 $\pm$ 1.22}\\
& Walk Backward & {\tiny 963.39 $\pm$ 15.37} & {\tiny 948.97 $\pm$ 52.66} & {\tiny 972.55 $\pm$ 5.23} & {\tiny 692.57 $\pm$ 12.34} & {\tiny 930.10 $\pm$ 21.75} & {\tiny 865.58 $\pm$ 8.87} & {\tiny 877.06 $\pm$ 2.66} & {\tiny 979.90 $\pm$ 2.01}\\
\cline{2-10}
& \textbf{Average} & {\tiny 673.64 $\pm$ 22.48} & {\tiny 691.71 $\pm$ 14.16} & {\tiny 598.04 $\pm$ 26.15} & {\tiny 304.38 $\pm$ 32.18} & {\tiny 465.27 $\pm$ 25.02} & {\tiny 474.44 $\pm$ 49.17} & {\tiny 533.92 $\pm$ 22.45} & {\tiny 824.45 $\pm$ 5.18}\\
\hline

\multirow{5}{*}{\rotatebox{90}{\textbf{Quadruped}}}
& Stand & {\tiny 798.26 $\pm$ 26.57 } & {\tiny 832.38 $\pm$ 6.82 } & {\tiny 662.94 $\pm$ 71.91} & {\tiny 133.62 $\pm$ 62.77} & {\tiny 203.62 $\pm$ 142.17} & {\tiny 146.67 $\pm$ 56.79} & {\tiny 104.27 $\pm$ 72.84} & {\tiny 940.15 $\pm$ 2.61}\\
& Run   & {\tiny 482.39 $\pm$ 12.43} & {\tiny 490.24 $\pm$ 10.38} & {\tiny 336.41 $\pm$ 62.08}& {\tiny 45.71 $\pm$ 16.64} & {\tiny 114.75 $\pm$ 27.86} & {\tiny 56.04 $\pm$ 3.61} & {\tiny 46.89 $\pm$ 10.22} & {\tiny 778.41 $\pm$ 3.80}\\
& Walk  & {\tiny 741.89 $\pm$ 44.19} & {\tiny 766.58 $\pm$ 52.30} & {\tiny 349.42 $\pm$ 57.94} & {\tiny 76.39 $\pm$ 18.15} & {\tiny 127.19 $\pm$ 45.80} & {\tiny 95.90 $\pm$ 26.59} & {\tiny 64.50 $\pm$ 16.20} & {\tiny 923.84 $\pm$ 1.79}\\
& Jump  & {\tiny 628.84 $\pm$ 14.59} & {\tiny 654.03 $\pm$ 12.57} & {\tiny 588.97 $\pm$ 137.98} & {\tiny 76.24 $\pm$ 21.63} & {\tiny 121.04 $\pm$ 45.80} & {\tiny 107.62 $\pm$ 41.35} & {\tiny 89.81 $\pm$ 32.16} & {\tiny 895.27 $\pm$ 2.44}\\
\cline{2-10}
& \textbf{Average} & {\tiny 662.85 $\pm$ 12.82} & {\tiny 685.81 $\pm$ 13.41} & {\tiny 484.44 $\pm$ 44.20} & {\tiny 82.99 $\pm$ 25.32} & {\tiny 141.65 $\pm$ 41.02} & {\tiny 101.56 $\pm$ 16.98} & {\tiny 76.37 $\pm$ 16.98} & {\tiny 884.42 $\pm$ 2.28} \\
\hline

\end{tabularx}

\vspace{0.15cm}
\caption{
Comparison of the performance of various URL algorithms on continuous control environments. For each algorithm, we report the mean and standard deviation across 4 seeds when evaluated for 10 episodes. The top table reports the methods whose inference time is within a few seconds, while the bottom table considers methods with inference time around 1-2 hours. 
}
\label{tab:continuous_psm}
\vspace{-0.3cm}
\end{sidewaystable}

We extend our empirical analysis of various URL paradigms and the algorithms derived using combinations to a continuous control setting. We use the \emph{Walker}, \emph{Cheetah} and \emph{Quadruped} environments in DeepMind Control Suite \citep{tassa2018deepmindcontrolsuite} and the ExoRL~\citep{yarats2022exorl} dataset as the offline dataset during the \emph{Reward-Free} phase and \emph{Reward-Based} phase (for some methods). The tasks in these environments are standard tasks used in the evaluation of zero-shot RL methods~\citep{touati2023does, agarwal2024proto}. We evaluate \emph{Reward-Based} strategies that have a wider task distribution (whose task distribution contains these tasks). We consider some of the fast policy extraction objectives, such as \textit{SF-based} and \textit{Fast Finetuning}, alongside the Direct SM strategies. We also use \textit{RL-based policy inference}, which is not as efficient as the ones mentioned earlier but has the widest task distribution. In this domain, we will primarily consider the efficient inference strategies for comparison. The \emph{RL Inference} will be used to illustrate how the takeaways carry from the previous experiments. The results can be seen in Table \ref{tab:continuous_psm}. We also compare against a Full RL oracle---training an RL policy to convergence for each task (requires almost double the number of samples as the other methods using representations). We also have two self-supervised learning objectives to compare against, namely AE (Auto-Encoders) and Ortho (Orthonormal representations). It can be argued that Orthonormal representations can be related to a lot of the methods studied here, such as Laplacian Representations and Successor Features.

\textbf{Key Observations and Takeaways: }The \emph{Fast Finetuning} strategy, which combines successor measures with world-model-style planning, improves performance over the Direct SM-based methods (by around 5\%). This improvement not only establishes the connection between world models and successor measures, but also validates the hypothesis about successful combinations. Both FB (an SF method) and PSM have a large $\Pi_z$, and world models have a large $\mathcal{T}$, making them a strong combination. \emph{SF Inference} performs best with World Models, again showing that combining these two paradigms is successful. GCRL and MISL, as in Figure \ref{fig:url_cc}, do not perform well with SF for the same reasons. Similarly, PVF performs well with SF. \emph{RL Inference} arguably has the widest task distribution and so it should work well if combined with a \emph{Reward-Free} objective having a large $\Pi_z$. Naturally, combining it with FB (SF), PSM, and PVF is performant, while combining it with MISL does not perform very well. It is interesting to note that the combinations of FB and PSM with \textit{RL Inference} were not as performant in the discrete domains. Furthermore, the combination of WM with \textit{RL Inference} is not very performant, as observed in Figure \ref{fig:url_cc}, though it performs better than the combination with MISL; still, WM + RL Inference underperforms compared to FB + RL Inference or PVF + RL Inference. 

\textbf{Limitations in our experimental evaluations: } The task space chosen in the gridworld experiments contains a significant proportion of goal-conditioned tasks, while the remaining tasks are generated using random network indicators, as in \citet{pvn}. Hence, these do not represent the full task distribution and introduce bias toward state-reaching tasks. As a result, methods such as GCRL, which can only solve goal-conditioned tasks, get around 50\% performance. The continuous domain (DM Control) uses the standard tasks defined by human-designed reward functions on the various environments. Clearly, purely goal-conditioned (or even MISL) methods cannot solve this task and therefore are not compared against it in Table \ref{tab:continuous_psm}. We combine these methods with other inference strategies to evaluate the combined algorithms. 

While the gridworlds allowed us to investigate these methods solely on the basis of the objective, such comparisons are harder in continuous domains. Some of these methods were proposed as online algorithms, and we implemented their offline versions for a fair comparison with other methods. We used a full-coverage dataset in gridworld, but the datasets used here, though well-covered, are still partially covered. Finally, there have been many past observations on factors that can affect performance in these domains \citep{barkley2025stealing, hussing2024dissectingdeeprlhigh, jajoo2026regularized}.

\vspace{-7pt}
\section{Conclusion and Future Work}
\vspace{-7pt}
The goal of unsupervised reinforcement learning is to enable reward-free pretraining to improve the efficiency of policy optimization. 
However, the abundance of recent work with disparate objectives complicates both identifying unexplored areas and differentiating existing methods.
In this work, we provide a framework to unify, analyze, and combine the several paradigms in URL.
We demonstrate that each of these methods can be traced back to optimizing a form of the successor measure.
Through this unified framework, we aim to formalize the assumptions and approximations made by various algorithmic paradigms, which provides a systematic process of combining them towards deriving new algorithms. 
This formalization also provides deep insights into the trade-off between the performance of algorithms over a distribution of tasks and the efficiency of their policy learning. 
In our empirical study over both discrete and continuous domains, we not only highlight this trade-off, but we also discuss the development of novel algorithms by combining paradigms and produce various performant combinations. The best combinations are the ones that align their policy and task spaces well. 
Thus, this work offers a deep theoretical understanding of unsupervised RL, a common basis for studying the advantages and limitations of different URL paradigms, and a systematic approach to developing novel unsupervised RL algorithms. 

This work, by showing equivalences across these paradigms, opens opportunities to use transfer learning objectives across methods. Some learning objectives have been shown to scale better than others. Using the deeper understanding of these methods, we aim to develop unsupervised learning algorithms that scale to complex domains as future work.

\acks{We would like to thank Claas Voelcker, Benjamin Eysenbach, Ishan Durugkar, Haoran Xu, Carl Qi and members of LARG and MIDI labs for valuable discussions and feedback during the research. SA, CC, HS, MR and AZ were supported by NSF 2340651, NSF 2402650, DARPA HR00112490431, and ARO W911NF-24-1-0193. This work has taken place in the Learning Agents Research
Group (LARG) at the Artificial Intelligence Laboratory, The University
of Texas at Austin.  LARG research is supported in part by the
National Science Foundation (FAIN-2019844, NRT-2125858, OIC-2535195),
the Office of Naval Research (N00014-24-1-2550), Army Research Office
(W911NF-17-2-0181, W911NF-23-2-0004, W911NF-25-1-0065), Lockheed
Martin, Lyda Hill Philanthropies, Nuro and Good Systems, a research
grand challenge at the University of Texas at Austin. JH is supported in part by a PhD fellowship from Two
Sigma Investments, LP. The views and
conclusions contained in this document are those of the authors alone.
Peter Stone serves as the Chief Scientist of Sony Corporate Technology
Center and receives financial compensation for that role.  The terms
of this arrangement have been reviewed and approved by the University
of Texas at Austin in accordance with its policy on objectivity in
research.}

\newpage
\appendix

\newpage
\section*{Appendix}

\section{Proofs}

\subsection{Proof of Proposition 1}

\begingroup
\renewcommand{\thetheorem}{1}
\rlu*
\endgroup

\begin{proof}
The algorithm contained in Algorithm Box~\ref{algobox} consists of two parts:

\textbf{Pretraining:} Learning $M^\pi(s, a, s^+), ~\forall ~s, a, s^+, \pi$.

\textbf{Inference:} Obtaining $\pi^*$ for the given reward function using the pretrained representations.

The pretraining step simply ensures that $M^\pi$ can be represented for any $s, a, s^+, \pi$. 

As long as this is true, the question is whether the inference step can produce optimal policies given that pretraining is true.
To argue whether the algorithm actually produces optimal policies for any reward function, we need to inspect inference. 

The inference $Q^* = \max_\pi \sum_{s^+} M^\pi(s, a, s^+)r(s^+)$ produces a $Q^* \geq Q^\pi$ for all $\pi$. Hence for any reward function, the corresponding policy, $\max_\pi \sum_{s^+} M^\pi(s, a, s^+)r(s^+)$ produces the optimal policy as long as $M^\pi$ correctly represents successor measures for all $\pi$s.

\end{proof}

\subsection{Proofs for Section 5.1}

\subsubsection{Proof of Theorem 4}

\rlugcrl*
\begin{proof}
    The proof follows simply from the definition of Q-function for goal conditioned RL. With reward function $r_z(s_t,a_t)=(1-\gamma)p(s_{t+1}=z|s_t,a_t)$, the Q-function is defined as:
    \begin{align}
        Q^{\pi_z}(s,a) &= (1-\gamma) \mathbb{E}_{\pi_z} \left[\sum_{t=0}^{\infty}[\gamma^t p(s_{t+1}=z|s_t,a_t)]\right] \nonumber\\
        &= M^{\pi_z}(s,a,z)
    \end{align}
\end{proof}

\subsection{Proofs for Section 5.2}
\label{app:misl_proof}
\subsubsection{Proof of Theorem 7}

\rlumisl*

\begin{proof}
    Start with the MISL conditional distribution $p(z|s^{+}, s)$, where $s$ is the starting state and typically omitted from MISL formulations, and $s^{+}$ is the current state, which is approximated by the variational distribution $q(z|s^{+}, s)$. Applying bayes rule gives:
    \begin{align}
        p(z|s^{+}, s)p(s^+|s) &= p(s^+|z,s)p(z|s) \nonumber\\
        \frac{p(z|s^{+}, s)p(s^+|s)}{p(z|s)} &= p(s^+|z,s) \nonumber\\
        \frac{q(z|s^{+}, s)p(s^+|s)}{p(z)} &\approx p(s^+|z,s)\nonumber\\
        \frac{q(z|s^{+}, s)p(s^+|s)}{(1 - \gamma)p(z)} &\approx M^{\pi_z}(s,s^+)
    \end{align}
    The second line replaces $p(z|s)$ with $p(z)$, because the skills in MISL are sampled independently of the starting state. $p(s^+|z, s)$ is the probability of seeing a future state $s^+$ starting from state $s$ and following a skill $z$. $p(s^+|z, s) = (1 - \gamma) \sum_{t>0} p(s_t = s^+| s, z) = (1 - \gamma) M^{\pi_z}(s, s^+)$. The final transformation utilizes the fact that $z$ is the parameterization of a policy. 
\end{proof}
\textit{Remark.} While $\frac{q(z|s^{+}, s)p(s^+|s)}{(1 - \gamma)p(z)}$ appears to be quite messy, note that the state-covering nature of MISL which arises from policies optimizing the reward $r(s^{+}) = \log q(z|s^+, s) - \log p(z)$ actually helps to remove the complexity. 

\subsection{Proofs for Section 5.3}

\subsubsection{Proof of Theorem 10}
\label{app:proofsf}

\rlusf*

\begin{proof}
    Successor Features assume $r = \phi z$ for some linear weight $z$. This assumption directly leads to $Q^\pi(s, a) = \psi^\pi(s, a)z$ where $\psi^\pi$ is the successor feature using the state features $\phi$.

    As $r = \phi z$, $\implies z = (\phi^T \phi)^{-1} \phi^T r$. 

    Substituting in $Q^{\pi_z}$ (following from Section \ref{sec:sf_survey}, $\pi$ is conditioned on $z$),

    \begin{equation}
        \begin{aligned}
            Q^{\pi_z}(s, a) &= \psi(s, a, z)z \\
            \implies Q^{\pi_z}(s, a) &= \psi(s, a, z) (\phi^T \phi)^{-1} \phi^T r
        \end{aligned}
    \end{equation}

    Following from $Q^{\pi_z} = M^{\pi_z} r$ for all $r$, it can be shown that $M^\pi = \psi(s, a, z) (\phi^T \phi)^{-1} \phi^T$. 
    
\end{proof}

\subsection{Proofs for Section 5.4}

\subsubsection{Proof of Theorem 12}

\rlupsm*

\begin{proof}
    Proto Successor Measure (PSM) \citep{agarwal2024proto} parametrizes successor measures using an affine decomposition, i.e., using basis and bias functions. Theorem 12 follows directly from the parameterization. 
\end{proof}

\subsection{Proofs for Section 5.5}

\subsubsection{Proof of Theorem 14}

\rlupvf*

\begin{proof}
    PVFs learn eigenvectors for the graph laplacian given by, 
    \begin{equation}
        \mathcal L = D - A
    \end{equation}
    where $D$ is the degree matrix and A is the adjacency matrix.

    The normalized graph laplacian is given by, $I - D^{-1/2}AD^{-1/2}$. The random walk operator is given by, 
    \begin{equation}
         L = I - T
    \end{equation}
    where $T = D^{-1}A$

    The Successor Representation(SR) ($\Psi^\pi$) is a quantity related to successor measures as, 

    \begin{equation}
        \Psi^\pi(s, s') = \sum_{t \geq 0} \gamma^t \mathbb P(s_t = s'|s_0 = s, \pi)
    \end{equation}

    Clearly, $M^\pi(s, s^+)$ is the same as $\Psi^\pi(s, s^+)$. Additionally, for a value function, $V^\pi = \Psi^\pi r = (I - \gamma P^\pi)^{-1} r$. This implies, $\Psi^\pi = (I - \gamma P^\pi)^{-1}$.

    The eigen-decomposition of SR and the graph Laplacians have been extensively studied by \cite{machado_eigenoptions, Stachenfeld_eigen, pvn}. They have shown that if $\phi$ is an eigenvector of the random walk operator ($L$), $\gamma \phi$ is the corresponding eigenvector for discounted random walk laplacian, $I - \gamma T$. And $(I -\gamma T)^{-1}$ has the corresponding eigenvector of $\gamma D^{-1/2}\phi$.

    Hence, \emph{if $\pi$ is uniform, i.e. $P^\pi=T$}, PVFs which finds the eigenvectors for the graph laplacians (random walk or normalized), also correspondingly obtain the eigenvectors for $M^{\pi_U}(s, s^+)$.
    
\end{proof}

\subsubsection{Comparison with PSM}

PSM~\citep{agarwal2024proto} has introduced the following theorem that compares the representational powers of PVFs compared to PSM: 

\begin{theorem}
    \citep{agarwal2024proto} Given a $d$-dimensional basis $\mathbf{B}: \mathbb{R}^n \rightarrow \mathbb{R}^d$, define $span\{\mathbf{B}\}$ as the span of all linear combinations of basis $\mathbf{B}$. Further define $span\{\mathbf{B} r\}$ as the span of inner products of all linear combinations of basis $\mathbf{B}$ and all possible reward functions $r$. Let $span\{\Phi^{vf}\}$ denote the space of the value functions spanned by $\Phi^{vf}$ while $\{span\{\Phi\}r\}$ denotes the space of value functions using the successor measures spanned by $\Phi$. For the same dimensionality of task (policy or reward) independent basis, $span\{\Phi^{vf}\} \subseteq \{span\{\Phi\}r\}$ for some $\Phi$.
\end{theorem}

The theorem suggests that given the same number of dimensions, $d$, any method that spans the space of successor measures represents a larger set of value functions from the methods that span the space of value functions. We present a short adaptation of the proof from \cite{agarwal2024proto}.

\begin{proof}
We need to show that any element that belongs to the set $span\{\Phi^{vf}\}$ also belongs to the set  $\{span\{\Phi\}r\}$.

Any element belonging to the set $\{span\{\Phi^{vf}\}\}$ is represented by,
    \begin{align*}
        V^\pi(s) &= \sum_i \beta_i^\pi \Phi^{vf}_i(s). 
    \end{align*}

Similarly, any element in $\{span\{\Phi\}r\}$ can be represented by, 

\begin{align*}
        V^\pi(s) &= \sum_i w^\pi_i \sum_{s'} \Phi_i(s, s') r(s') 
    \end{align*}

It is possible to show that for every element in $\{span\{\Phi^{vf}\}\}$, there exists some element in $\{span\{\Phi\}r\}$ but the reverse is not true. Only when $\Phi_i(s, s') = \sigma_i(s) \eta_i(s')$ for some $\sigma$ and $\eta$, can an element from $\{span\{\Phi\}r\}$ is present in $\{span\{\Phi^{vf}\}\}$.

\end{proof}

\subsection{Proofs for Section 5.6}

\subsubsection{Proof of Theorem 18}

\rluacro*
\begin{proof}
    Starting from the definition of $K$ step inverse dynamics $p(a|s, s^+)$, where $s^{+}$ is a state $K$ steps distant, $\pi_\beta$ is the behavior policy and $f(a, s,s^{+})$ is the learned inverse dynamics, and the definition of $M^{\pi_\beta}_K(s,a,s^{+}) = \mathbb E_{\pi_\beta}p(s^{t+k}=s^{+}|s^t,a^t)$, we can apply bayes rule to achieve the transformations:
    \begin{align}
    p(a|s, s^{+},\pi_\beta)p(s^{+}|s,\pi_\beta) &= p(s^{+}|a,s,\pi_\beta)p(a|s,\pi_\beta) \nonumber\\
    \frac{p(a|s, s^{+},\pi_\beta)p(s^{+}|s,\pi_\beta)}{p(a|s,\pi_\beta)} & = p(s^{+}|a,s,\pi_\beta) \nonumber\\
    \frac{p(a|s, s^{+},\pi_\beta)p(s^{+}|s,\pi_\beta)}{\pi_\beta(a|s,\pi_\beta)} & = p(s^{+}|a,s,\pi_\beta) \nonumber\\
    \frac{f(a, s, s^{+})p(s^{+}|s,\pi_\beta)}{\pi_\beta(a|s)} & \approx p(s^{+}|a,s) \nonumber\\
    \frac{f(a|s, s^{+})p(s^{+}|s,\pi_\beta)}{\pi_\beta(a|s)} & \approx M^{\pi_\beta}_K(s,a,s^{+})
    \end{align} 
    Notice that line 3 utilizes the fact that $p(a|s)$ in the offline distribution is the definition of the behavior policy, and line 4 uses the learned inverse dynamics to approximate the true inverse probability, where the learned inverse dynamics are learned according to $\pi_\beta$. 
\end{proof}

\subsection{Proofs in Section 5.7}

\subsubsection{Proof of Theorem 21}

\wm*

\begin{proof}
    For single step dynamics world model, $M^\pi(s, a, s^+)$ can be given as, 

    \begin{equation}
    M^\pi(s, a, s^+) = \mathbb{E}_{s\sim\mu, \pi, t \sim Geom(1-\gamma)}[\Pi_{t=1}^{T-1}p(s_t|s_{t-1}, a_{t-1})\pi(a_t|s_t) p(s_T = s^+|s_{T-1}, a_{T-1})]
\end{equation}

\end{proof}

\section{Extended Related Work}
\label{sec:extended_related_work}

We have discussed the prior work on relations between various URL paradigms in the main text. In this extended related work section, we discuss prior work within each URL paradigm. While not a comprehensive survey, the extended related work will provide a deeper analysis of the broad URL paradigms and the discussions within them. 

\subsection{Goal-Conditioned RL}
\label{sec:gcrl_survey}

Goal-Conditioned RL (GCRL) refers to a class of algorithms that learn policies (and value functions) to reach goal states $g \in \mathcal{G}$. While GCRL is a popular paradigm for multi-task RL~\citep{goyal2021pixl2r, wantlin2025consistent}, it has also been used by methods for representation learning~\citep{ma2022vip, park2024foundationpolicieshilbertrepresentations}, skill learning~\citep{variational_gcrl, parkmetra}, as a high-level policy in hierarchical policy learning~\citep{park2023hiql,chuck2020hypothesis,chuck2023granger}, and in factored settings~\citep{chuck2024control,chuck2025null} to select goal factors. 

The challenge with GCRL has been dealing with sparse rewards, which limits policy learning. %
Past research has used diverse formulations to provide dense learning signals for policy learning \citep{durugkar2021adversarial, wang2023d} and exploration \citep{agarwal2023f, lee2019efficient}. 
A common strategy has been to augment the goal-reaching rewards with intrinsic learning signals, i.e. $r = r_{ext} + r_{int}$. The extrinsic reward $r_{ext}$ is the sparse goal-reaching reward, which is $0$ for most transitions. $r_{ext}$ is augmented with an intrinsic reward $r_{int}$ that is dense and provides the necessary learning signal. This intrinsic reward can take the form of goal-directed shaping rewards \citep{durugkar2021adversarial} or curiosity-driven rewards that promote exploration \citep{pathak2017curiosity}. Other commonly used strategies include goal relabeling \citep{her} and distribution matching \citep{agarwal2023f}. 

\subsubsection{Shaping Rewards}

One way to define $r_{int}$ is as increasing reward density closer to the goal. These rewards often require additional information about the environment. This information could be extracted through pre-known priors such as metrics \citep{harutyunyanexpressing2015, akella2023distributional, Ding_2023}, through expert demonstrations \citep{wang2023d, goyal2021pixl2r, reward_from_demonstrations, vecerik2017leveraging}, or inferred from environment interactions \citep{durugkar2021adversarial, chen2021reinforcement}. Since $r$ is different from $r_{ext}$, the optimal policy for $r$ will also, in general, be different from the desired policy (the optimal policy for $r_{ext}$). \cite{Ng1999PolicyIU} discussed the policy invariance when $r_{int}$ takes the form of potential-based shaping reward: 
$r_{int} = \gamma  f_p(s') - f_p(s)$ for some state based potential function $f_p$ (Note that the GCRL literature typically uses $\phi$ to represent the potential function. We use $f_p$ to avoid overloading $\phi$, which is used to describe state embeddings). 
Regardless, approaches have defined intrinsic rewards using various other forms \citep{nair2018visual, variational_gcrl}. A large number of these approaches \citep{durugkar2021adversarial, wang2023d, chen2021reinforcement} define $r_{int}$ as policy-dependent, which makes the reward, $r$, non-Markovian.

\subsubsection{Goal Relabeling}

The other main strategy for providing dense signals is converting failed trajectories into successful ones by relabeling the goal. Specifically, if a goal-conditioned trajectory, $\tau(g) = [s_0, a_0, s_1, a_1, ..., s_T]$ has $s_T \neq g$, it can be relabeled as $\tau(s_T)$, i.e., a successful trajectory towards the goal $s_T$. Referred to as Hindsight Relabeling \citep{her}, this strategy has been adopted widely \citep{lanka2018archeraggressiverewardscounter, curriculum_her,li2020generalized,chuck2025null}. Several recent GCRL methods \citep{park2024foundationpolicieshilbertrepresentations, park2023hiql, ghosh2023reinforcement, huang2024goalreaching} use this relabeling trick as a default way of sampling trajectories from the buffer. 

\subsection{Mutual-Information-based Skill Learning}
\label{sec:skill_learning_survey}

Another common paradigm for unsupervised RL is Skill Learning, i.e., learning diverse skill policies. Often, these methods represent the skills using a latent variable $z \in Z$ (where $Z$ is the skill space) and corresponding skill-conditioned policies as $\pi(a|s,z)$ or $\pi_z$~\citep{zheng2025can,gregor2016variational,park2023controllability,campos2020explore,laskin2022cic,wang2024skild,hu2024disentangled, baumli2021relative}. 
Skill learning algorithms can be further classified into different categories based on the objective used to characterize the \textit{diversity} of the skill policies. Mutual-Information-Based Skill Discovery or Mutual-Information-Based Skill Learning (MISL) refers to methods that characterize the \textit{diversity} of skills using mutual information. Explicitly, they learn skills by maximizing the mutual information $I(S; Z)$, where $Z$ is the random variable representing skill and $S$ is a random variable derived from the state visitation, such as the final state ($s_T$)~\citep{gregor2016variational}, any state along a skill-conditioned trajectory ($s_t$)~\citep{eysenbach2018diversity}, or the transition $(s_t, s_{t+1})$~\citep{baumli2021relative} encountered in the skill-conditioned trajectory. The forward formulation has been used by \cite{laskin2022cic,campos2020explore} and  \cite{eysenbach2021information}. This view is useful for studying skill learning from the exploration or state-coverage perspective. The reverse view is useful for learning skill-conditioned policies $\pi_z$ and is therefore commonly used in most MISL work \citep{daiyn, variational_gcrl}. The marginal distribution of skills in this view, $p(z)$, is often fixed to a uniform discrete \citep{eysenbach2018diversity} or continuous distribution \citep{variational_gcrl}. Recently, variations of the original mutual information objective have been proposed, including the Wasserstein dependency measure~\citep{parkmetra}, factorized mutual information~\citep{hu2024disentangled,hu2025slac}, and conditional mutual information based on objects or interactions~\citep{wang2024skild}.

Early work in MISL revealed a tight connection with empowerment~\citep{eysenbach2018diversity}, in which the skill parameter $z$ can be considered to parameterize the action sequences $\vec A$. Adding the initial-state parameter to the MISL objective gives $I(S;Z|S_0=s_0)$, where MISL optimizes a variational lower bound on computing empowerment, a perspective that also ties empowerment closely to GCRL~\citep{pmlr-v139-choi21b}. This perspective has been recently extended to Empowerment-based skill discovery~\citep{levy2024latent}. 

Another class of skill discovery algorithms that differs from MISL, but has received less attention, is \emph{Feature-Diversity-based Skill Learning}. These methods~\citep{zahavy2022discovering, leon2024discovering, tolguenec2024exploration, zahavydiscovering2021} maximize the distance between successor features of skills.

\cite{eysenbach2021information} showed that skills can be obtained using a convex combination of other skills, providing strong motivations towards using the discovered skills to plan and learn hierarchical policies for complex tasks \citep{eysenbach2018diversity, levy2023hierarchical}. Recent approaches \citep{parkmetra, zheng2025can} have used this observation to construct different skills by composing reward functions using discovered skills. The discovered skills have also been viewed from the lens of policy initialization and exploration~\citep{eysenbach2018diversity, eysenbach2021information}.

\subsection{Successor Features}
\label{sec:sf_survey}

SFs depend on the choice of state features, $\phi(s)$.
A number of methods have used simple heuristic-based features such as fixed, random, or Fourier features~\citep{barreto2018successor, zhu2024distributional} while others have used different learning objectives to add inductive biases to these features ~\citep{park2024foundationpolicieshilbertrepresentations,zheng2025can, jajoo2026regularized}. \cite{fb} and \cite{agarwal2024proto} use successor-measure-based learning to jointly learn state features and their successor features. SFs can be closely related to General Value Functions~\citep{gvf} and Universal Successor Features Approximators~\citep{borsa2018universal}. In fact, recent SF methods combine SFs with General Value Functions to obtain value functions for a wide distribution of rewards. 

Zero-shot RL~\citep{touati2023does} has recently been developed to obtain policies quickly, without any gradient updates, for a wide variety of reward functions. The majority of these methods~\citep{fb, park2024foundationpolicieshilbertrepresentations, jajoo2026regularized, bagatella2026td} fall under the paradigm of SFs. While these are traditionally offline methods trained on large exploratory datasets, recent developments have enabled online training through exploration~\citep{urpi2025epistemicallyguided}, regularization to human datasets~\citep{tirinzoni2025zero}, or online finetuning~\citep{sikchi2025fast}. These have also been expanded to imitation learning settings~\citep{pirotta2024fast}.  

\subsection{Laplacian Representations}
\label{sec:lap_survey}

 Laplacian Representations are broadly referred to as methods that use the eigenvectors of the graph Laplacian of the MDP. Computing the normalized Laplacian can be difficult; hence, methods such as PVF~\citep{mahadevan2007proto} have used the eigenvectors of the random walk operator for a random policy. While methods such as \cite{machado_eigenoptions} used representations from PVFs, recent methods \citep{wulaplacian, pvn} use more tractable approximations to estimate the eigenvectors of the graph Laplacian, which scale better with deep learning methods. A common approximation comes from graph drawing objectives~\citep{wulaplacian}. Several recent methods~\citep{gomez2024proper, wang2021towards} have extensively used graph drawing to approximate these eigenvectors. Spectral decomposition of the transition kernel has also been widely studied~\citep{renspectral, gao2025spectral, voelckerdoes, jajoo2026regularized} and is related to the eigenvector decomposition of the graph Laplacian. Methods using this decomposition \citep{renspectral, gao2025spectral} assume a simpler low-rank MDP, i.e., an MDP where the transition kernel and reward function can be linearized using these features. 

 These representations can be used to span value functions, such as in PVFs~\citep{pvf_icml} and later work~\citep{pvn, bellemare2019geometricperspectiveoptimalrepresentations}, to describe options~\citep{machado_eigenoptions, machado2017laplacian}, span reward functions~\citep{touati2023does, wulaplacian} and define shaping rewards~\citep{wulaplacian, wang2021towards}. 

\subsection{World Modeling}
\label{sec:wm_survey}

A different class of methods aims to abstract the entire dynamics of the MDP. ``World Models" refers to a broad class of methods that learn the dynamics of the environment. They could be single-step dynamics \citep{pddm}, latent dynamics \citep{Hafner2020Dream}, multi-step generations \citep{ding2024diffusion, janner2022planning}, state space models \citep{Hafner2020Dream} or geometric models \citep{thakoorgpi2022}. The inference style generally requires some form of planning, depending on the cost of search and the way the world model is defined. For instance, if the method learns single-step dynamics \citep{mbpo, pddm}, often a planning algorithm such as CEM (cross-entropy method) or MPPI (model predictive path integral control) is used to obtain the optimal policy. Alternatively, other methods \citep{hafner2023mastering, janner2019trust} use the learned single-step dynamics model to imagine rollouts for a few steps and perform policy optimization using classical RL algorithms. Methods that generate long sequences, such as \cite{ding2024diffusion} and \cite{janner2022planning}, plan by sampling multiple candidate trajectories. 

\subsubsection{Single-Step Dynamics}

The simplest world model is a single step dynamics model $p_\theta(s'|s, a)$ which can be used to rollout trajectories for any policy, $\pi$ as $p^\pi(\tau) = p(s_0) \Pi_t p_\theta(s_{t+1}|s_t, a_t) \pi(a_t | s_t)$. Several proposed algorithms \citep{pddm, janner2019trust, Hafner2020Dream} have used this simple world model. Some of these methods \citep{pddm} have used planning-based objectives like CEM, MPPI to obtain an action by looking ahead for a few steps using the learned dynamics model, others \citep{janner2019trust, hafner2023mastering} have combined it with model-free algorithms as a means to improve sample efficiency for the underlying RL algorithm. 

\subsubsection{Multi-Step Trajectories}

The success of generative models has spurred investigation into world models capable of predicting several steps at once. Naturally, these mitigate the compounding errors observed in single-step models. Unlike single-step dynamics, these are policy-dependent because they need to predict several steps of interleaved policy and dynamics. Some of these methods \citep{jackson2024policyguided, ding2024diffusion} also predict the rewards obtained along the trajectory and thus can be combined with model-free policy optimization algorithms. Others \citep{ajay2023is, janner2022planning} simply generate state-action trajectories and can be used for trajectory optimization. Multi-step dynamics modeling does not always mean generating the entire trajectory at once; it could also mean generating a state from the future density \citep{farebrother2025temporal, lawson2026selfpredictive}, which can be used to compute the expected return. Multi-step trajectory generation methods have seen significant success in recent years in the development of foundation models \citep{farebrother2025temporal}.

\subsubsection{Latent Dynamics}

The recent success in world models can also be attributed to the use of latent dynamics. These could be dynamics models over latent states ~\citep{hafner2023mastering, hafnerdream, planet, fujimoto2025towards} or latent actions~\citep{wang2026factored, zhang2025what, qiu2026self}. The use of latent states has been crucial in scaling world models to larger input spaces such as images. Latent dynamics models have been used to model both single-step dynamics \citep{mbpo, planet, hafnerdream} and multi-step trajectory models \citep{xie2025latent}. State-Space Models \citep{planet, hafnerdream, doerr2018probabilistic} are commonly used to model latent states and their dynamics and have been successfully extended to POMDPs.

\subsection{Controllable Representations}
\label{sec:cr_survey}

A controllable representation is one in which only the features of the state that can change as a result of the policy are captured, and all other information is excluded. The controllable features are well described by the \textit{endogenous} state of an Exogenous-MDP.

\begin{definition} (Exogenous Markov Decision Process~\citep{efroni2022provably}). An exogenous-MDP (Exo-MDP) is a Block MDP where the observation $s$ can be factored into two parts $s=(x, \xi)$ where $x\in \mathcal{X}$ is the endogenous state and $\xi \in \Xi$ is the exogenous state. The transitions of the exogenous and endogenous components of the state are independent as follows: $P(s' | s,a) = P(x' | x, a) P(\xi' | \xi)$.
\end{definition}

Methods such as \citep{rudolphlearning, islam2023agent, efroni2022provably} attempt to learn an encoder $\phi : \mathcal{S} \rightarrow \mathcal{X}$ that only captures the endogenous components of the state. Notably, ACRO~\citep{islam2023agent} learns the encoder $\phi$ by performing a multi-step inverse dynamics prediction between two states $k$ steps apart. The optimization is as follows,

\begin{equation}
\phi^\star \in \arg\max_{\phi \in \Phi} \; 
\mathbb{E}_{\substack{t \sim U(0, N) \\ k \sim U(0, K)}} 
\log \left( P\left(a_t \mid \phi(s_t), \phi(s_{t+k})\right) \right),
\end{equation}
where $N$ is the maximum length of the episode and $K$ is the time horizon of interest. A small modification to this objective, as shown in \citet{levine2024multistepinverseneed}, provably extracts the full $N$-step endogenous state. In contrast, Action-Bisimulation~\citep{rudolphlearning} learns a discounted infinite-horizon representation of controllability based on a minimal single-step inverse dynamics representation. The bisimulation metric~\citep{ferns2011bisimulation} is based on the bisimulation relation~\citep{givan2003equivalence} and learns a representation to approximately obey the following relation:
\begin{align}
    \psi(s_i) &= \psi(s_j)  \\
    P(\mathcal{G} \mid s_i, a) &= P(\mathcal{G} \mid s_j, a) \quad \forall a \in \mathcal{A}, \forall \mathcal{G} \in \mathcal{S}_{AB} \nonumber
\end{align}
where $\mathcal{S}_{AB}$ is the partition of $\mathcal{S}$ under the relation $AB$ (the set of all groups $\mathcal{G}$ of equivalent states),
$
P(\mathcal{G} \mid s, a) = \sum_{s' \in \mathcal{G}} p(s' \mid s, a),
$
and $\psi : \mathcal{S} \rightarrow \mathcal{Z}$ is a representation such that $P(a \mid \psi(s), \psi(s')) = P(a \mid s, s') \quad \text{for all } s, a, s'$. The single-step representation $\psi(s)$ learns the features required to predict the action that causes a transition. This representation is the basis of action-bisimulation because it filters out features that do not provide any signal to predict the action.

\section{Experimental Evaluations}
\label{sec:exp}

For each method, we measure the performance as the fraction of states on which they predicted the optimal action correctly. Along with performance, we measure the number of trainable parameters during inference and wall clock time as means of measuring efficiency. The performance, number of trainable parameters, and wall clock times are given in Table~\ref{tab:tradeoff}.

\begin{table}[h!]
\centering
\small
\begin{tabularx}{\textwidth}{|p{2.5cm}|X|X|X|X|X|}
\hline
\textbf{Algorithm Class} & \textbf{Goal} & \textbf{RNI} & \textbf{Overall} & \textbf{\# Trainable Params} & \textbf{Wall Clock Time(s)}\\
\hline

GCRL & 0.98 & 0.0 & 0.49  & 0  &  0  \\
\hline

MISL & 0.383 & 0.731 & 0.557  & 0  & 0.02   \\
\hline

SF & 0.837 & 0.814 & 0.826  &  0 &  0.00  \\
\hline

PSM & 0.906 & 0.937 & \textbf{0.922}  & 50 &  40.62  \\
\hline

PVF & 0.739 & 0.720 & 0.730  & 200  & 45.86   \\
\hline

CR & 0.871 & 0.773 & 0.822  & 26112  &  55.70  \\
\hline

WM & 0.880 & 0.830 &  0.855 &  588800 & 383.21   \\
\hline
RL & 0.967 & 0.898 & \textbf{0.932}  & 588800  & 70.34   \\
\hline
GCRL+SF & 0.772 & 0.764 & 0.768  & 0  & 0.03   \\
\hline
MISL+SF & 0.696 & 0.814 & 0.755  & 0  &  0.01  \\
\hline 
PVF + SF & 0.798 & 0.839 &  0.819 & 0  &  0.01  \\
\hline
\end{tabularx}
\vspace{0.1cm}
\caption{Performance and Efficiency of different Methods (mean over 4 seeds)}
\label{tab:tradeoff}
\vspace{-0.5cm}
\end{table}

\subsection{Cross-Combinations}
\label{app:cc}

The performance, number of trainable parameters, and wall clock times are given in Table \ref{tab:perf_cc}. We have used the dimensionality of the latent that we perturb in FF as the number of trainable parameters for it.

\begin{table}[h!]
\centering
\small
\begin{tabularx}{\textwidth}{|p{2.5cm}|Y|Y|Y|Y|Y|}
\hline
\textbf{Algorithm Class} & \textbf{Goal} & \textbf{RNI} & \textbf{Overall} & \textbf{\# Trainable Params} & \textbf{Wall Clock Time(s)}\\
\hline

GCRL+SF & 0.772 & 0.764 & 0.768  & 0  & 0.03 \\
\hline

MISL+SF & 0.696 & 0.814 & 0.755  & 0  &  0.01   \\
\hline

PSM + SF & 0.912 & 0.828 & \textbf{0.870}  & 0 &  0.01  \\
\hline

PVF + SF & 0.798 & 0.839 &  0.819 & 0  &  0.01   \\
\hline

CR + SF & 0.678 & 0.823 & 0.751 & 0  &  0.01  \\
\hline

WM + SF & 0.889 & 0.748 &  0.818 &  0 & 0.01   \\
\hline
GCRL+RL & 0.505 & 0.531 & 0.518  & 26112  & 49.72   \\
\hline
PSM+RL & 0.735 & 0.695 & 0.715  & 26112  &  53.49  \\
\hline 
FB + RL & 0.635 & 0.646 &  0.639 & 26112  &  52.91  \\
\hline
WM + RL & 0.749 & 0.689 &  0.719 & 26112  &  53.17  \\
\hline

CR + RL & 0.871 & 0.773 & 0.822  & 26112  &  55.70  \\
\hline
FB + FF & 0.834 & 0.841 &  0.837 & 50  &  0.05  \\
\hline
PSM + FF & 0.912 & 0.929 &  0.921 & 50  &  48.61  \\
\hline
\end{tabularx}
\vspace{0.1cm}
\caption{Performance and Efficiency of different Cross-Combinations (mean over 4 seeds)}
\label{tab:perf_cc}
\vspace{-0.5cm}
\end{table}

\section{Additional Unsupervised RL Methods}
While this work draws equivalences between several major classes of Unsupervised RL algorithms, we certainly do not cover all possible methods. This is not because we do not believe that these methods have relevant equivalences, but rather for time and space constraints. In this section, we mention a number of additional directions that we believe share links, if not explicit reductions, to the successor measure. In representation learning, Bootstrap your own latent~\citep{grill2020bootstrap} and Contrastive RL~\citep{eysenbach2022contrastive} show close similarities with both action representations and successor features. Empowerment~\citep{klyubin2005empowerment,eysenbach2018diversity} has long been linked to mutual information skills, while the graph Laplacian~\citep{machado2017laplacian} and reward-free world models~\citep{ha2018world,fujimoto2025towards} show close ties to spectral methods. Inverse reinforcement learning~\citep{ng2000algorithms,ghasemipour2020divergence} and even behavior cloning~\citep{ke2021imitation,brohan2023rt} might be seen as identifying a particular expert visitation distribution. Finally, exploration methods utilize estimates of the current state visitation distribution either through counts~\citep{burda2018exploration,bellemare2016unifying} or curiosity~\citep{wang2023elden,burda2018large, pathak2017curiosity}, and have close ties with mutual information objectives. As we can see, this work just begins a process of finding similarities and differences between existing reward-free methods. Through this work, we hope to clarify the avenues for cross-pollination and improvement in identifying the best tools when learning policies in complex environments.

\vskip 0.2in
\bibliography{ref_new}

\end{document}